\pdfoutput=1
\documentclass[utf8]{FrontiersinHarvard}

\usepackage{url,hyperref,microtype,subcaption,xcolor}
\usepackage[onehalfspacing]{setspace}
\usepackage{booktabs}
\usepackage{multirow}
\usepackage{algorithm}
\usepackage{algorithmic}
\usepackage{placeins}

\def\keyFont{\fontsize{8}{11}\helveticabold}
\def\firstAuthorLast{Fu {et~al.}}
\def\Authors{Lian Fu\,$^{1,*}$, Shuxiang Xie\,$^{1}$, Itsuki Hirako\,$^{1}$, Lun Miao\,$^{1}$ and Takeshi Oishi\,$^{1}$}
\def\Address{$^{1}$Institute of Industrial Science, The University of Tokyo, Tokyo, Japan}
\def\corrAuthor{Lian Fu}
\def\corrEmail{lianfu@g.ecc.u-tokyo.ac.jp}

\begin{document}
\onecolumn
\firstpage{1}

\title[ArtField]{ArtField: Novel View Synthesis with Articulated Motion via Implicit Neural Representations}
\author[\firstAuthorLast]{\Authors}
\address{}
\correspondance{}
\extraAuth{}

\maketitle

\begin{abstract}
\section{}

	Implicit Neural Representations (INRs) are the standard tool for novel view synthesis of rigid scenes, but articulated objects, whose rigid links move through joints, remain difficult to model.
	Existing INR-based methods either treat articulation as a generic non-rigid deformation, which lacks kinematic constraints and extrapolates poorly, or assign a separate neural primitive to every link, which fragments the representation and causes artifacts at joint boundaries.
	We propose ArtField, a framework that renders articulated objects at novel views and novel articulation states from posed multi-view images of two endpoint configurations.
	ArtField represents the whole object in a single canonical neural field with a semantic responsibility head, so that individual parts are rigidly transformed through composite rendering without any per-part network.
	The responsibility head is supervised by an interchangeable, uncertainty-aware front end: a vision-language agent names the rigid parts, prompts SAM3 with positive and negative points, and re-prompts the views that fail a multi-view consistency check. Views that are never approved are excluded from supervision, and the accepted part masks are frozen before training.
	Articulation is recovered without a joint-type prior as a general $\mathrm{SE}(3)$ transform by geometry-seeded Monte Carlo search and gradient refinement, and converted to a screw representation for joint reporting and motion interpolation.
	A guarded dual-state refinement then improves endpoint appearance while rolling back any update that degrades the recovered geometry or motion.
	On the public SAPIEN and DTA datasets, ArtField recovers every joint axis to within $0.2^\circ$ without a type prior, renders the best novel views among methods that use posed RGB only, and on the DTA dataset outperforms depth-supervised baselines that are given the joint types.

\tiny
\keyFont{\section{Keywords:} articulated objects, novel view synthesis, implicit neural representations, neural radiance fields, type-free articulation recovery}
\end{abstract}

\begin{figure*}[tb]
	\centering
	\includegraphics[width=\linewidth]{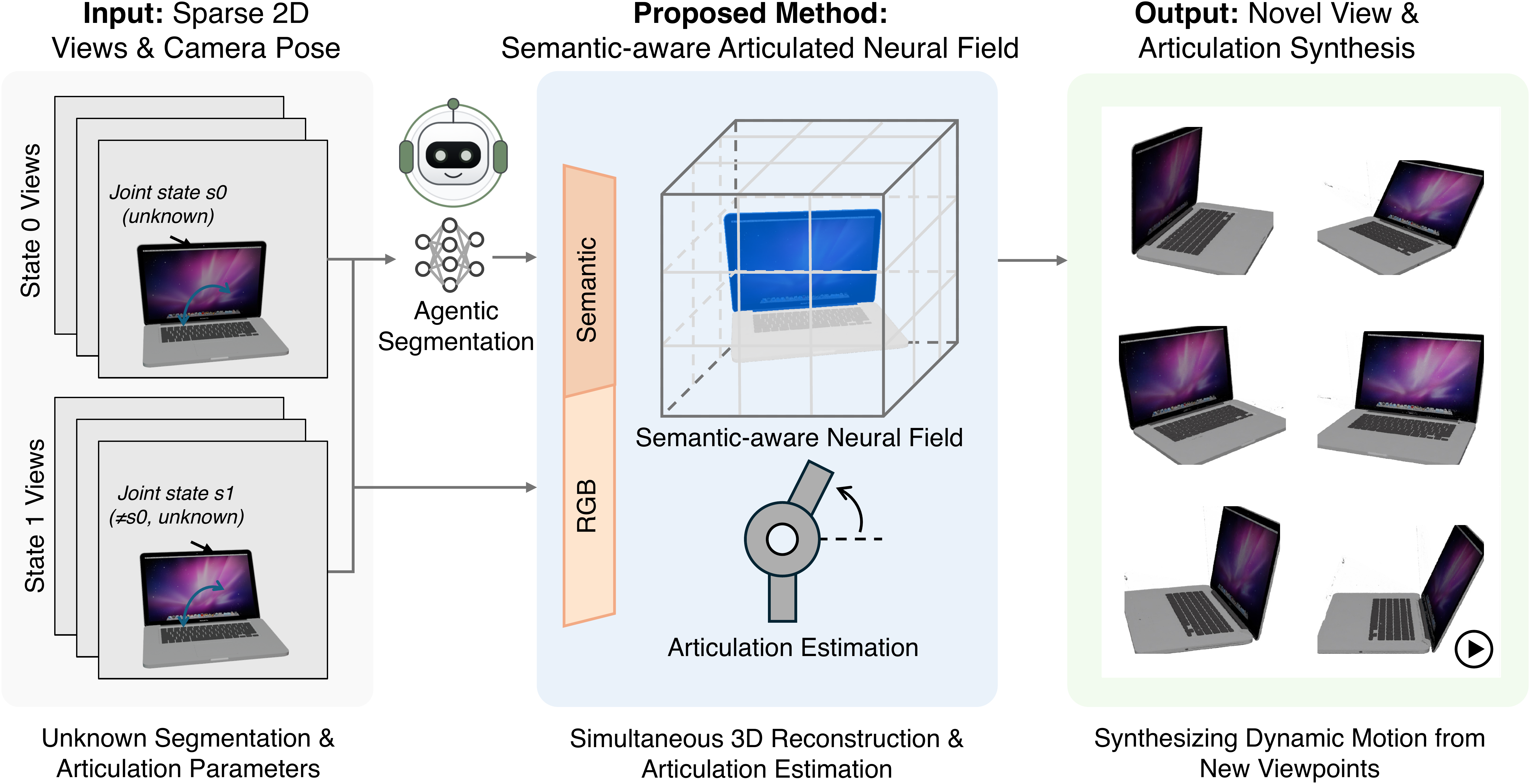}
	\caption{Overview of ArtField. \textbf{Input:} posed multi-view image sets $I_0$ and $I_1$ captured at two articulation states, with unknown part segmentation and joint parameters. \textbf{Method:} an agentic segmentation front end (Section~\ref{sec:semantic}), in which a vision-language model prompts a foundation segmenter and verifies the returned link masks, provides part evidence. A single semantic-aware neural field (Section~\ref{sec:architecture}) with color, density, and semantic heads represents the whole object, and the articulation between the two states is estimated as a rigid transform in $\mathrm{SE}(3)$ (Section~\ref{sec:mc_init}) without a joint-type prior. \textbf{Output:} renderings of the object from novel viewpoints and at novel articulation states, including states that were never observed.}
	\label{fig:intro}
\end{figure*}

\section{Introduction}

Modeling the geometry, appearance, and kinematic structure of articulated objects is a fundamental problem in robot vision with significant implications for embodied AI \citep{luoPhysPartPhysicallyPlausible2025a, daiAutomatedCreationDigital2025} and the generation of simulation-ready robot descriptions \citep{liuDifferentiableRobotRendering2024,linAutoURDFUnsupervisedRobot2025a, louRoboGSPhysicsConsistent2025}.
In contrast to static objects, articulated objects are composed of rigid links connected by movable joints.
This inherent structure introduces distinct difficulties for 3D reconstruction and rendering.
These challenges become especially pronounced when attempting to generalize to novel view synthesis and previously unseen articulation configurations, the task illustrated in Figure~\ref{fig:intro}.

The advent of Implicit Neural Representations (INRs), including NeRF~\citep{mildenhallNeRFRepresentingScenes2021} and 3D Gaussian Splatting~\citep{kerbl3DGaussianSplatting2023a}, has transformed 3D scene representation.
One line of INR-based work models articulation as a general non-rigid deformation~\citep{swaminathanLEIALatentViewInvariant2025,caiKnowledgeNeRFFewshot2025,songREACTOReconstructingArticulated2024a}.
While these approaches perform well for interpolation, they lack explicit kinematic constraints, such as part-level rigidity, and therefore often struggle to extrapolate to unseen poses.
An alternative strategy explicitly incorporates kinematic structure by assigning separate neural primitives to individual links~\citep{dengArticulateYourNeRF2024,liuBuildingInteractableReplicas2024,shenGaussianArtUnifiedModeling2025},
which enables direct kinematic control but fragments the representation and can introduce inconsistencies at joint boundaries.
The two families thus trade kinematic explicitness against representational coherence, and neither achieves controllability, geometric consistency, and generalization to unseen articulation states at the same time.

This raises a natural question: \textit{Can we model an articulated object with explicit kinematic control using a single, unified neural field?}
We propose ArtField, a framework that represents the entire object within a single network while maintaining the ability to control individual parts.
Key to our approach is the integration of a semantic responsibility field alongside the color and density fields.
This allows us to apply rigid transformations to specific semantic parts via composite rendering, combining the flexibility of implicit representations with the controllability of explicit kinematic models.

The semantic responsibility field has to be supervised by part evidence, and we obtain this evidence without manual labels by casting semantic acquisition as a vision-language agent with tool use \citep{schickToolformerLanguageModels2023,yinVisionasInverseGraphicsAgentInterleaved2026}.
A vision-language model \citep{openaiGPT4TechnicalReport2024a} first inspects both endpoint image sets, names the rigid subassemblies of the object, and identifies the one that moves. It then places positive and negative point prompts on an indexed grid and calls a promptable segmenter, SAM3 \citep{carionSAM3Segment}, as a tool.
Rather than trusting the returned link masks, the loop verifies them without ground truth by triangulating the centroid of each link mask across views, and a rejected view is handed back to the agent for re-prompting for up to three rounds.
Views that remain unresolved are withheld from supervision instead of being guessed, and the agent's output is frozen before training, so neither the renderer nor the pose optimizer ever queries a language model.
In this way the open-vocabulary part knowledge of foundation models is used as one interchangeable source of part evidence, while the single neural field lifts it into a consistent 3D semantic representation.

Furthermore, simultaneously optimizing geometry and articulation parameters from RGB images is unstable and prone to local minima.
To address this, we recover a general rigid transform in $\mathrm{SE}(3)$ using geometry-seeded Monte Carlo hypothesis search.
The recovered transform is then converted to a screw representation for motion interpolation and joint reporting.
Finally, a guarded dual-state appearance stage updates only the color branch after pose and semantic responsibilities have been stabilized, and rolls back candidates that degrade endpoint or motion quality.

Our main contributions are summarized as follows:
\begin{itemize}
	\item We present ArtField, a unified implicit neural representation framework that achieves novel view and
	articulation synthesis using a single network guided by
	semantic fields.
	\item We cast part-evidence acquisition as a verify-and-reprompt vision-language agent that drives a promptable segmenter, so that no manual part labels are required and unresolved views are withheld from supervision instead of being guessed.
	\item We introduce geometry-seeded, type-free articulation recovery in a general $\mathrm{SE}(3)$ space, followed by screw extraction and guarded dual-state appearance refinement.
	\item Evaluations on the public SAPIEN and DTA datasets show articulation accuracy on par with or better than baselines that are given the joint type and depth, and the best novel-view quality among methods that use posed RGB images only.
\end{itemize}

\section{Related Work}

\subsection{Implicit Neural Representations}
Implicit neural representations (INRs) are a class of methods that represent 3D information with learnable parameters \citep{yuPixelNeRFNeuralRadiance2021}.
The strong representational capability of INRs enables high-fidelity reconstruction of geometry \citep{chenG2SDFGeometryGuidedNeural2025}, appearance \citep{fridovich-keilKPlanesExplicitRadiance2023} and semantics \citep{voraNeSFNeuralSemantic2021} from multi-view images.
INRs can be flexibly integrated into various learning-based pipelines \citep{liDDNSLAMRealTime2025}, thanks to their differentiable nature \citep{gielisseEndtoEndImplicitNeural2025}.
The superior performance of INRs in static scenes has motivated researchers to extend them to dynamic \citep{zhong3DLiDARMapping2024,wu4DGaussianSplatting2024} and articulated \citep{gopalBetsuBetsuMultiViewSeparable2025,lewisSPLATARTArticulatedGaussian2025} scenarios.
ArtField treats the neural field as an interchangeable backbone: our implementation uses a multiresolution hash encoding \citep{mullerInstantNeuralGraphics2022}, but the composite rendering and articulation recovery described below do not depend on this choice.

\subsection{Articulated Object Modeling}

Articulated object modeling has been widely studied.
Some of the early works focus on estimating the articulation parameters of articulated objects \citep{hartantoHandMotionguidedArticulationSegmentation2020, heppertCARTOCategoryJoint2023, liuSemiWeaklySupervisedObject2023, fuCAPTCategorylevelArticulation2024}.
Recently, INRs have been introduced to this task \citep{hsuBuildingDigitalTwins2023, zhangLearningNeuralImplicit2023, wengNeuralImplicitRepresentation2024, dengArticulateYourNeRF2024}.
A-SDF \citep{muASDFLearningDisentangled2021} is a pivotal implicit-function approach to this task: it learns a disentangled latent space that encodes shape and articulation separately, so that unseen instances can be animated at unseen joint angles.
Later methods \citep{heppertCARTOCategoryJoint2023, hsuBuildingDigitalTwins2023} adopt a common encoder-decoder architecture, which first encodes the input RGB image into a latent representation, then uses an INR as the geometry decoder to reconstruct the object, and uses a separate articulation decoder to estimate the articulation of the object.

A second group models articulation as a soft deformation of a single field.
LEIA \citep{swaminathanLEIALatentViewInvariant2025} conditions a NeRF on a latent view-invariant state embedding through a hypernetwork, REACTO \citep{songREACTOReconstructingArticulated2024a} proposes quasi-rigid blend skinning, and Knowledge NeRF \citep{caiKnowledgeNeRFFewshot2025} transfers kinematic models to novel objects with few-shot learning.
While these approaches interpolate well between observed states, they lack explicit kinematic constraints such as part-level rigidity, which often leads to geometric distortions when extrapolating to unseen articulation states.

Novel view synthesis has also been used as supervision for explicit part-level models. \citet{weiSelfsupervisedNeuralArticulated2022} use a differentiable renderer and separate parts from two-state observations by leveraging motion as a cue, optimizing motion parameters to distinguish between movable and static parts during registration.
PARIS \citep{liuPARISPartlevelReconstruction2023} reconstructs the object at the part level with two implicit neural fields, while predicting the articulation motion parameters explicitly.
Articulate Your NeRF \citep{dengArticulateYourNeRF2024} utilizes a separate segmentation voxel grid alongside the neural field to model articulated objects.
Interactive methods have also been proposed \citep{xiaDRAWERDigitalReconstruction2025, jiangPhysTwinPhysicsInformedReconstruction2025,yuGeneralizableArticulatedObject2025,jiangDexSim2Real2BuildingExplicit2025}, which combine robot manipulation with differentiable rendering to reconstruct articulated objects.

Other primitives like 3D Gaussians \citep{kerbl3DGaussianSplatting2023a} have also been used in articulated object modeling \citep{lewisSPLATARTArticulatedGaussian2025,guoArticulatedGSSelfsupervisedDigital2025,wuREArtGSReconstructingGenerating2025}.
Robo-GS \citep{louRoboGSPhysicsConsistent2025} proposes a hybrid representation combining mesh geometry, 3D Gaussian kernels, and physics attributes.
This hybrid representation allows for a fully differentiable rendering pipeline, achieving high-fidelity rendering with Gaussian Splatting.
Part$^2$GS \citep{yuPart2GSPartawareModeling2025} and ArtGS \citep{liuBuildingInteractableReplicas2024} utilize a dual-branch architecture to separately model static and dynamic components of articulated objects using 3D Gaussians.
GaussianArt \citep{shenGaussianArtUnifiedModeling2025} builds 3D Gaussians in a canonical space but relies on depth maps for supervision.
GEAR \citep{liGEARGEometrymotionAlternating2026} alternates between refining the Gaussian geometry and the joint motion, which yields very accurate axes on single joints, but it is given the joint types and uses ground-truth depth and SAM masks as weak supervision, and its clustering-based initialization is sensitive when moving parts touch.
In contrast, ArtField keeps geometry, appearance, and part responsibilities in one canonical field, imposes strict rigidity on each part through composite rendering, recovers the joint type itself, and needs neither depth nor per-part primitives.

\subsection{Foundation Models and Vision-Language Agents for Part Evidence}

The Segment Anything family, including SAM2 \citep{raviSAM2Segment} and SAM3 \citep{carionSAM3Segment}, has demonstrated strong promptable segmentation capabilities.
Recent works have begun to utilize these models to lift 2D segmentation to 3D representations.
For instance, some methods assign semantics to implicit neural representations by distilling features from 2D foundation models \citep{cenSegmentAny3D2025}, while others use them for tracking articulated objects \citep{kerrRobotSeeRobot2024}.

A parallel line of work turns large language and vision-language models into agents that reason over several steps \citep{weiChainofThoughtPromptingElicits2022,wangMultimodalChainofThoughtReasoning2025}, call external tools \citep{schickToolformerLanguageModels2023}, and improve their output by spending additional test-time computation on iterative generation and verification \citep{snellScalingLLMTestTime2024,ashutoshLLMsCanSee2025}.
In vision, such agents reconstruct or edit scenes through closed write-run-render-compare-revise loops \citep{yinVisionasInverseGraphicsAgentInterleaved2026}, and multimodal LLMs with referential grounding \citep{chenShikraUnleashingMultimodal2023} or 3D-aware inputs \citep{hong3DLLMInjecting3D2023,wuSpatialMLLMBoostingMLLM2025} can localize object parts from language.
For articulated objects, URDFormer \citep{chenURDFormerPipelineConstructing2024} and Real2Code \citep{mandiReal2CodeReconstructArticulated2024} predict kinematic structure from images, the latter by having an LLM write joint code over segmented part boxes. URDF-Anything \citep{liURDFAnythingConstructingArticulated2025} lets a 3D multimodal LLM jointly segment parts and predict joint parameters, and A3VLM \citep{huangA3VLMActionableArticulationAware2024} outputs articulation-aware affordances for robot manipulation \citep{maiLLMRoboticBrain2023,zitkovichRT2VisionLanguageActionModels2023}.
These methods produce simulation assets or action proposals, and their joint estimates inherit the coarse spatial grounding of the language model. None of them renders photorealistic novel views or novel articulation states.

ArtField uses an agent in a deliberately narrow role.
A vision-language model names the rigid subassemblies, prompts SAM3 with positive and negative points, and re-prompts the views whose link masks fail a geometric consistency check, so that part evidence is obtained without manual labels.

\section{Materials and Methods}
\label{sec:Methodology}

\subsection{Problem Definition}
We consider an articulated object observed by posed multi-view images in two endpoint states.
The object consists of $N_{\mathrm{L}}$ rigid links: a static link $L_0$ and one or more moving links $L_i$, $i\ge 1$, each carrying its own transform. For clarity, we describe a single moving link $L_1$.
Unlike a joint-specific formulation, the training procedure does not require the joint type to be known.

Let $I_0$ and $I_1$ denote the image sets captured at the two endpoint states, indexed by $0$ and $1$.
The task is to reconstruct a canonical geometry and appearance field, recover the relative rigid motion between the two states, and render novel camera poses and interpolated articulation states.
The motion of the moving link between the two states is represented by a general transform $\mathcal{T}_{\Phi}\in\mathrm{SE}(3)$:
\begin{equation}
\mathbf{x}_1 = R\mathbf{x}_0 + \mathbf{t}, \qquad R\in\mathrm{SO}(3),\quad \mathbf{t}\in\mathbb{R}^3.
\label{eq:se3_transform}
\end{equation}
Internally, $R$ is parameterized by a unit quaternion, and the translation is written about a geometry-seeded pivot $\mathbf{p}$ as $\mathbf{t}=\mathbf{p}-R\mathbf{p}+\Delta\mathbf{t}$, so that a pure rotation about $\mathbf{p}$ has a zero residual $\Delta\mathbf{t}$ and a pure translation has $R=I$.
The pivot is held fixed during the coarse search stages and released during gradient refinement (Section~\ref{sec:training}).
After recovery, the transform is converted to a screw representation, so the joint type is an output of ArtField rather than an input.

\begin{figure}[t]
	\centering
	\includegraphics[width=0.7\textwidth]{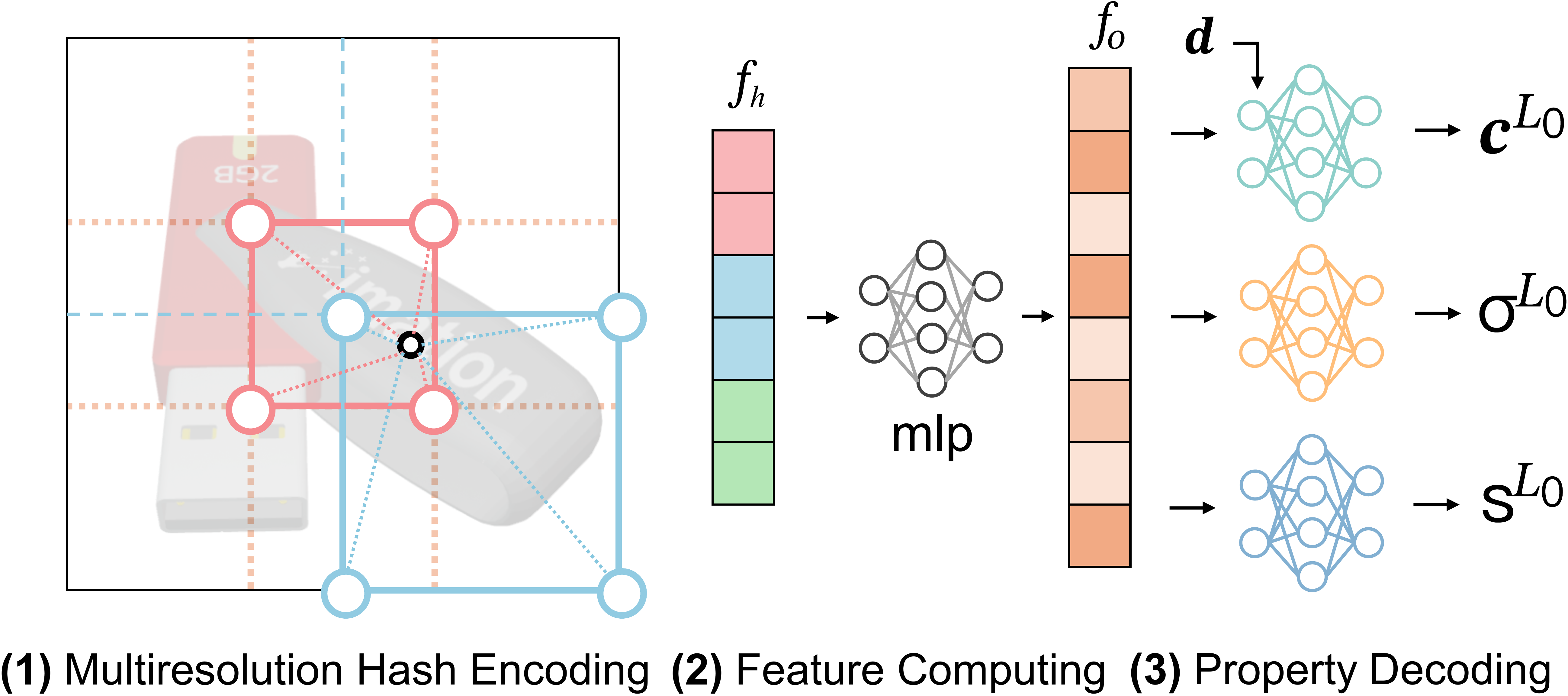}
	\caption{The canonical neural field $F_\Theta$ of ArtField.
		\textbf{(1)}~A multiresolution hash encoder~\citep{mullerInstantNeuralGraphics2022} maps the query point $\mathbf{x}$ to a feature $f_h$.
		\textbf{(2)}~A shared MLP compresses $f_h$ into $f_o$.
		\textbf{(3)}~Three heads decode $f_o$ into view-dependent color $\mathbf{c}$, density $\sigma$, and per-link semantic logits $\mathbf{s}$, whose softmax gives the link responsibilities $\mathbf{w}$.
		Density and semantics depend on position only, so one field serves every link.
	}
	\label{fig:field}
\end{figure}

\subsection{Architecture of ArtField}
\label{sec:architecture}
ArtField consists of a canonical implicit neural field $F_\Theta$, an interchangeable part-evidence front end that supervises its semantic head (Section~\ref{sec:semantic}), and an $\mathrm{SE}(3)$ transformation module $\mathcal{T}_\Phi$.
Training first establishes the field and its semantic responsibilities, then recovers the articulation with geometry-seeded Monte Carlo search followed by gradient refinement, and finally applies guarded dual-state appearance refinement (Section~\ref{sec:training}).
This subsection describes the two learned components, $F_\Theta$ and $\mathcal{T}_\Phi$.

The neural field $F_\Theta$ follows the encoder-decoder design of Instant Neural Graphics Primitives \citep{mullerInstantNeuralGraphics2022} to represent the geometry and appearance of the articulated object.
Additionally, $F_\Theta$ is equipped with a semantic head to predict the link association of each point, enabling part-level rendering and manipulation.
$F_\Theta$ is a continuous volumetric function, as illustrated in Figure~\ref{fig:field}.
This function maps a 3D coordinate $\mathbf{x} \in \mathbb{R}^3$ and a viewing direction $\mathbf{d} \in \mathbb{S}^2$ to an emitted color $\mathbf{c} \in \mathbb{R}^3$, density $\sigma \in \mathbb{R}$, and a semantic logit vector $\mathbf{s} \in \mathbb{R}^{N_{\mathrm{L}}}$.
$N_{\mathrm{L}}$ is the number of links.
The color depends on both $\mathbf{x}$ and $\mathbf{d}$, whereas $\sigma(\mathbf{x})$ and $\mathbf{s}(\mathbf{x})$ depend on position only.
The link responsibilities $\mathbf{w}(\mathbf{x})=\mathrm{softmax}(\mathbf{s}(\mathbf{x}))\in[0,1]^{N_{\mathrm{L}}}$ give the probability of point $\mathbf{x}$ belonging to each link.

\begin{figure*}[t]
	\centering
	\includegraphics[width=\linewidth]{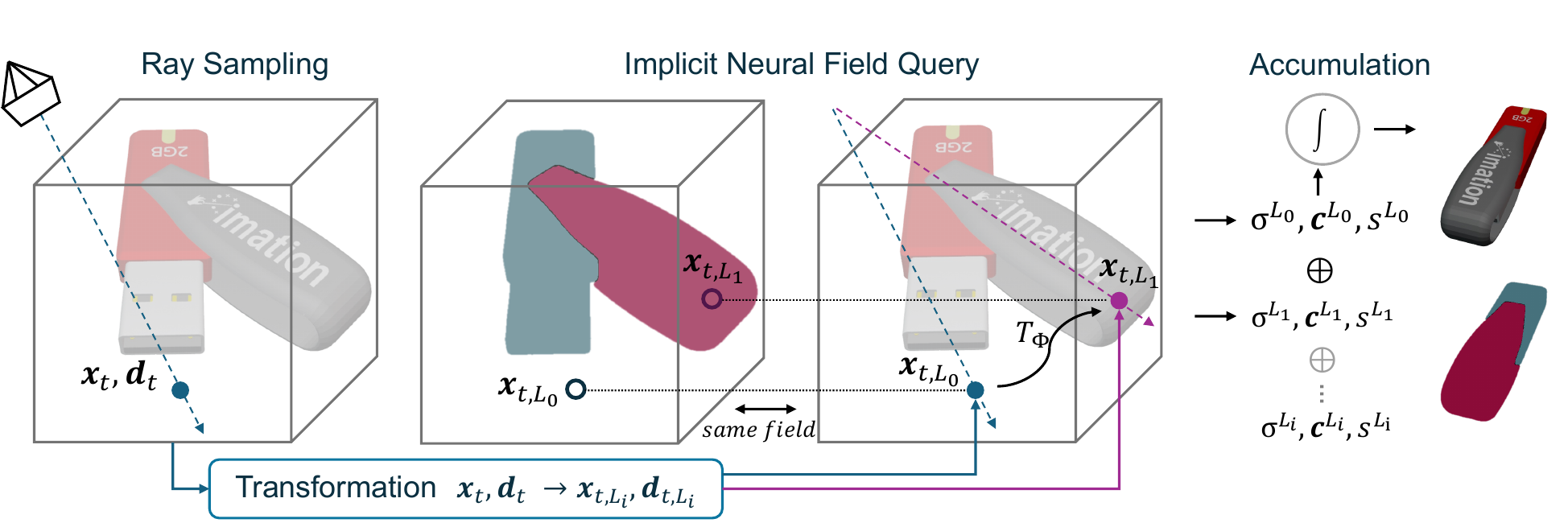}
	\caption{Semantic-guided composite rendering with a single canonical field.
		The per-link division of the object is expressed by the semantic responsibility head of $F_\Theta$ rather than by separate fields.
		\textbf{Ray sampling:} for a target camera and motion state, samples $\mathbf{x}_t=\mathbf{o}+t\mathbf{d}$ are taken along each ray $\mathbf{r}$.
		\textbf{Field query:} every sample is inverse-warped into the canonical frame of each link branch, the identity for the static link $L_0$ and $\mathcal{T}_{\Phi}^{-1}$ for the moving link $L_1$, giving $\mathbf{x}_{t,L_i}$ and $\mathbf{d}_{t,L_i}$. The same field is queried at these points for color $\mathbf{c}_{ti}$, density $\sigma_{ti}$, and link responsibility $w_{ti}$, and the branch density is softly gated as $\widetilde{\sigma}_{ti}=w_{ti}\sigma_{ti}$ instead of an $\arg\max$ assignment.
		\textbf{Accumulation:} the samples of all branches are mapped back to the observation ray, stably sorted by (ray, depth), and composited in a single volume-rendering pass, which preserves a consistent occlusion order across links. The same weights yield the rendered opacity and link responsibilities used for supervision.}
	\label{fig:rendering}
\end{figure*}

Notably, ArtField is architecture-agnostic about the neural field.
It is compatible with various representations such as NeRF, TensoRF \citep{chenTensoRFTensorialRadiance2022}, or K-planes \citep{fridovich-keilKPlanesExplicitRadiance2023}.
In our implementation, we adopt a hash-based \citep{mullerInstantNeuralGraphics2022} encoder for efficient feature extraction.
The decoder follows a NeRF-style MLP structure, containing heads for $\mathbf{c}$, $\sigma$, and $\mathbf{s}$.

The transformation $\mathcal{T}_{\Phi}$ maps points from the canonical space to the desired configuration.
Although the module can be implemented with different rotation parameterizations \citep{shen3DRotationEquivariantQuaternionNeural2020}, we use a normalized quaternion and a residual translation so that the same interface covers revolute and prismatic motion.
The learnable parameter set is
$\Phi = \{\mathbf{q}, \Delta\mathbf{t}, \mathbf{p}\}$,
where $\mathbf{q}$ is a unit quaternion, $\Delta\mathbf{t}$ is the translation residual of Equation~\eqref{eq:se3_transform}, and $\mathbf{p}$ is the geometry-seeded pivot about which the rotation is expressed.
During computation, $\mathcal{T}_\Phi$ is written as the homogeneous transform:
\begin{equation}
	\mathcal{T}_\Phi = \begin{bmatrix}
		R               & \mathbf{t} \\
		\mathbf{0}^\top & 1
	\end{bmatrix},
\end{equation}
where $R=R(\mathbf{q})\in\mathrm{SO}(3)$ and $\mathbf{t}=\mathbf{p}-R\mathbf{p}+\Delta\mathbf{t}$, so that revolute and prismatic motions share one $\mathrm{SE}(3)$ parameter space.
The screw axis and scalar motion parameter are obtained after recovery by applying the logarithm map to $\mathcal{T}_\Phi$.
If the rotational component is below a small threshold, the motion is represented by its translation direction and magnitude. Otherwise the screw axis, pivot, and rotation angle are reported.
This type-free parameterization avoids switching objectives or parameter spaces when the motion type is not known in advance.
All operations are differentiable, so the transform can be refined jointly with the neural field using visual supervision.

\begin{figure*}[tb]
	\centering
	\includegraphics[width=\linewidth]{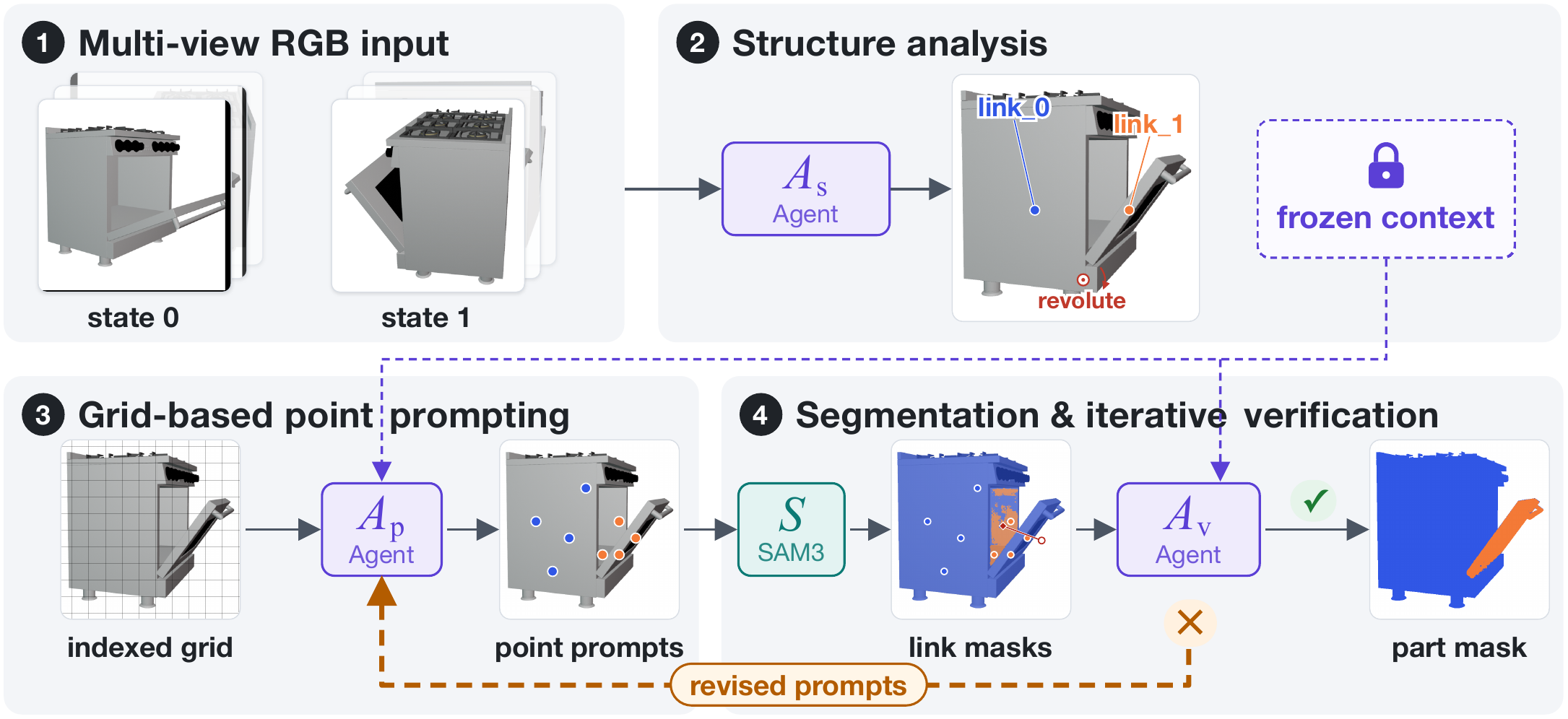}
	\caption{Semantic acquisition pipeline.
		\textbf{(1)} Posed multi-view RGB images of the two endpoint states are the input.
		\textbf{(2)} From $N_c$ views per state, the structure agent $A_{\mathrm{s}}$ names the rigid subassemblies and reports which one moves and its joint type. The context is frozen and shared by every later query (purple dashed lines).
		\textbf{(3)} Each view is overlaid with a grid of pitch $g$, the prompting agent $A_{\mathrm{p}}$ returns cells inside every declared link, and the cell centers become point prompts.
		\textbf{(4)} The segmenter $S$ is prompted with these points, and the largest multimask candidate that contains all positives and no negatives is kept. The link masks are verified in two ways: a cross-view anchor check, which triangulates a 3D anchor for each link from the link-mask centroids of the other views and flags the view when the reprojected anchor lies farther than $\tau_a$ from the centroid of the current mask, and a review of the composed part mask by the verifying agent $A_{\mathrm{v}}$. A flagged view re-enters the loop with revised positive and negative cells on a finer grid (orange dashed loop back to step 3) for at most $R_{\max}$ rounds. An accepted part mask is frozen before training, and a view without approval is excluded from supervision.}
	\label{fig:sampipeline}
\end{figure*}

\subsection{Semantic Acquisition}
\label{sec:semantic}
The semantic head is supervised by part masks, which assign a part label to every pixel of a view, and unresolved views are simply excluded from this supervision.
We obtain these labels without manual annotation by casting part-evidence acquisition as an agent loop (Figure~\ref{fig:sampipeline}) in which a vision-language model acts in three roles, a structure agent $A_{\mathrm{s}}$, a prompting agent $A_{\mathrm{p}}$, and a verifying agent $A_{\mathrm{v}}$, and drives a promptable segmenter $S$.
$A_{\mathrm{s}}$ first inspects the two endpoint image sets, names the rigid subassemblies of the object, and reports which of them change between the states. This structure is frozen and shared by every later query.
Each image is then overlaid with an indexed grid, and $A_{\mathrm{p}}$ returns grid cells inside every declared link. The cell centers become point prompts, and the cells of the other links act as negative prompts for each link.
$S$ is prompted with these points per image, and among its candidate link masks the one that agrees with both the positive and the negative prompts is kept.

The link masks of a view are composed into one part mask, which is verified without ground truth in two ways.
Geometrically, the centroids of each link mask across views triangulate a shared 3D anchor, and a view whose reprojection residual exceeds a fixed threshold is rejected. Semantically, $A_{\mathrm{v}}$ reviews the composed part mask and either accepts it or returns a revised prompt set.
Rejected views re-enter the loop with the revised prompts for a bounded number of rounds, and if a declared link still has no reliable link mask, the view is excluded from semantic supervision rather than guessed.
The accepted part masks are frozen before field training, so neither model is queried by the renderer or the pose optimizer.
The front end is interchangeable: any part masks, including ground-truth part masks, supervise the semantic head in the same way.

Objects with several moving parts are handled by the same loop, applied per link.
The structure step declares the number of moving rigid groups and returns a link tree in which parts that never move between the two states are merged into one class, so a movable-looking part that never moves cannot create a spurious class.
When $S$ is prompted for one link, the positive cells of all other links serve as its negative prompts, and the resulting link masks compete per pixel, so that adjacent parts such as two doors on a common hinge are segmented against each other rather than against the body alone.
The anchor check and the review are likewise per link: only the links that are wrong are re-prompted, and a view in which any link remains unresolved after the bounded rounds is excluded from semantic supervision.
The concrete instantiation of the loop and its behavior on a SAPIEN object are reported in Section~\ref{sec:frontend}.

\subsection{Semantic-guided Composite Rendering}
\label{sec:rendering}
ArtField renders all parts within a single unified neural field, unlike \citet{liuPARISPartlevelReconstruction2023}, which uses separate fields per part, and \citet{dengArticulateYourNeRF2024}, which relies on auxiliary voxel grids.
The rendering pipeline is illustrated in Figure~\ref{fig:rendering}.

Given a target camera and motion state, a sample $\mathbf{x}_t=\mathbf{o}+t\mathbf{d}$ is inverse-warped into the canonical coordinate system of each link branch.
Querying $F_\Theta$ at the canonical point $\mathbf{x}_{t,L_i}$ returns color $\mathbf{c}_{ti}$, density $\sigma_{ti}$, and link responsibility $w_{ti}$ for sample $t$ and link $L_i$.
Instead of an $\arg\max$ decision, the default gate softly attenuates branch density as $\widetilde{\sigma}_{ti}=w_{ti}\sigma_{ti}$.
This keeps link boundaries differentiable and reduces discontinuities caused by uncertain evidence.

Samples produced by all branches are transformed back to the observation ray and stably sorted by the pair (ray index, depth).
After sorting, the samples of all branches on ray $\mathbf{r}$ are re-indexed by a single index $m=1,\dots,M$ in increasing depth, with $\widetilde{\sigma}_m$, $\mathbf{c}_m$, and $w_{m,i}$ denoting the gated density, color, and responsibility of the $m$-th sorted sample.
A single volume-compositing pass then evaluates
\begin{equation}
	\hat{C}(\mathbf{r}) = \sum_{m=1}^{M} T_m \alpha_m \mathbf{c}_m, \quad T_m = \exp\left(-\sum_{k=1}^{m-1} \widetilde{\sigma}_k \delta_k\right),
	\label{eq:volume_rendering_discrete}
\end{equation}
where $\delta_m=t_{m+1}-t_m$ and $\alpha_m=1-\exp(-\widetilde{\sigma}_m\delta_m)$.
The same weights give the rendered foreground opacity $\hat{A}(\mathbf{r})=\sum_{m} T_m\alpha_m$ and the rendered link responsibility $\hat{w}_i(\mathbf{r})=\sum_{m} T_m\alpha_m w_{m,i}$.
The common sorting and compositing step preserves a consistent occlusion order instead of independently blending branch renderings.

Spatial skipping is kept compatible with this scheme.
Occupancy-based transmittance estimators reduce unnecessary samples in volume rendering \citep{liNerfAccEfficientSampling2023}. For each branch we inverse-transform the ray, sample it against the canonical occupancy grid, and restore the sample depths on the observation ray before the common sort, so the static-geometry assumption of the occupancy estimator still holds.
Random background colors, foreground-balanced ray sampling, and alpha supervision are used during training to reduce white fog, floating density, and background-dominated gradients.

\subsection{Multi-stage Training Pipeline}
\label{sec:training}
Jointly optimizing the transformation module $\mathcal{T}_\Phi$ and the neural field $F_\Theta$ from scratch is unstable due to the non-convex nature of 3D motion estimation.
We therefore decouple the procedure into four stages: (1) canonical field and semantic training, (2) geometry-seeded Monte Carlo articulation search, (3) gradient pose refinement, and (4) guarded dual-state appearance refinement.

\subsubsection{Canonical Field and Semantic Training}
We begin training with the first observation set $I_0$.
In this stage, the transformation module $\mathcal{T}_\Phi$ is frozen as an identity function.
We supervise $F_\Theta$ with color, foreground alpha, and the available part evidence.
For color, we use an $\ell_2$ loss between rendered color $\hat{C}(\mathbf{r}_p)$ and ground truth color $C(\mathbf{r}_p)$:
\begin{equation}
	\label{eq:color_loss}
	\mathcal{L}_{\text{color}} = \frac{1}{|I_0|} \sum_{p \in I_0} \|\hat{C}(\mathbf{r}_p) - C(\mathbf{r}_p)\|^2,
\end{equation}
where $|I_0|$ denotes the number of sampled pixels.
For semantics, let $y_{p,i}\in\{0,1\}$ be the one-hot part label of pixel $p$. We use cross-entropy between $y_{p,i}$ and the rendered responsibility $\hat{w}_i(\mathbf{r}_p)$ only over the set $V$ of pixels that carry a part label:
\begin{equation}
	\mathcal{L}_{\text{semantic}} = -\frac{1}{|V|} \sum_{p \in V} \sum_{i=1}^{N_{\mathrm{L}}} y_{p,i} \log \hat{w}_i(\mathbf{r}_p).
\end{equation}
An alpha term supervises foreground occupancy with the binary foreground mask $A(\mathbf{r}_p)$,
\begin{equation}
	\mathcal{L}_{\alpha} = \frac{1}{|I_0|} \sum_{p \in I_0} \big(\hat{A}(\mathbf{r}_p) - A(\mathbf{r}_p)\big)^2,
\end{equation}
giving the total loss $\mathcal{L}=\mathcal{L}_{\text{color}}+\lambda_{\mathrm{sem}}\mathcal{L}_{\text{semantic}}+\lambda_{\alpha}\mathcal{L}_{\alpha}$.

\subsubsection{Geometry-seeded Monte Carlo Recovery}
\label{sec:mc_init}
\begin{figure*}[tb]
	\centering
	\includegraphics[width=\linewidth]{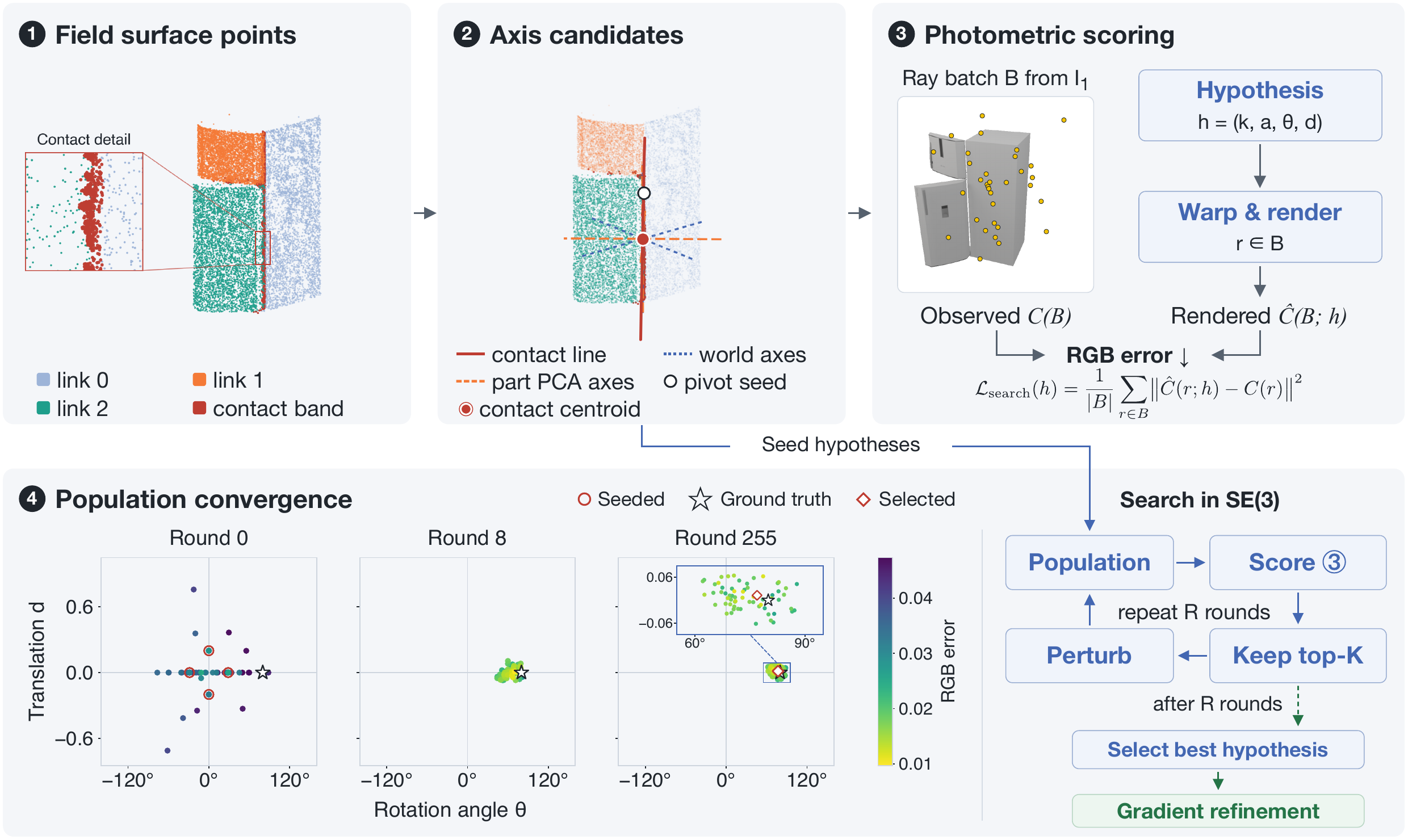}
	\caption{Geometry-seeded Monte Carlo recovery pipeline.
		\textbf{(1)} Canonical surface points colored by link, with the contact band magnified.
		\textbf{(2)} Axis candidates for link 2 through the contact centroid (red dot): the contact line, part PCA axes, and world axes. The hollow circle marks the pivot seed.
		\textbf{(3)} Photometric scoring of a hypothesis on a ray batch $B$ from $I_1$ (yellow dots).
		\textbf{(4)} Link-2 population at rounds 0, 8, and 255 (inset: final population). Circles mark seeded hypotheses, the star ground truth, and the diamond the selected hypothesis. Each round scores the population on a fresh ray batch, keeps the top-$K$ elites, and refills the rest with bounded perturbations of the elites. After $R$ rounds the best hypothesis enters gradient refinement.}
	\label{fig:mcseed}
\end{figure*}

After canonical field training, we use density and part semantics to extract high-confidence surface points of the moving and the static link. Figure~\ref{fig:mcseed} illustrates the procedure.
Moving-link points within a small distance of the static link form the contact band, whose centroid and principal direction define the contact line.
Candidate axis lines through the contact centroid are the contact line, the principal axes of the moving link, and the world-coordinate axes, and the centroid of the voxel contact region serves as the pivot seed.
Each candidate line is instantiated as a revolute and as a prismatic hypothesis with both signs of motion, so the first search round covers the principal revolute and prismatic basins in a common $\mathrm{SE}(3)$ space instead of relying on uniform random samples to encounter a valid joint model.
The resulting candidates are progressively refined in $\mathrm{SE}(3)$, and the best photometric hypothesis is passed to gradient pose refinement.

During a search round, every motion hypothesis $\mathbf{h}_i\in\mathrm{SE}(3)$ is evaluated on the same batch $B$ of foreground-balanced rays sampled from $I_1$, where $\hat{C}(\mathbf{r}_p;\mathbf{h}_i)$ denotes the color rendered under hypothesis $\mathbf{h}_i$.
The search score is RGB-only so that noisy or incomplete part masks cannot reject a photometrically correct motion:
\begin{equation}
	\mathcal{L}_{\mathrm{search}}(\mathbf{h}_i)=\frac{1}{|B|}\sum_{p\in B}\|\hat{C}(\mathbf{r}_p;\mathbf{h}_i)-C(\mathbf{r}_p)\|^2.
	\label{eq:mc_loss}
\end{equation}
The best hypotheses are carried to the next round unchanged, and the rest of the population is refilled with bounded perturbations of them in axis, pivot, angle, and translation.
New rays are sampled between rounds, and after the last round the global best and the final elites are re-scored on a large common ray set to reduce overfitting to one ray batch.
The winner initializes the gradient pose refinement stage.

\subsubsection{Gradient Pose Refinement}
Starting from the best hypothesis, $\mathbf{q}$ and $\Delta\mathbf{t}$ are optimized by gradient descent on the same photometric loss as Equation~\eqref{eq:mc_loss} over freshly sampled foreground-balanced rays of $I_1$, while the canonical field remains fixed.
The pivot $\mathbf{p}$, fixed during the search, is released in this stage so that the rotation center can move off the geometric seed.
Once the endpoint transform is recovered, the screw parameters are extracted and intermediate motion is generated by interpolating along the screw, which keeps the rotation center fixed and avoids pivot drift.

\subsubsection{Guarded Dual-state Appearance Refinement}
After pose recovery, we freeze $\mathcal{T}_\Phi$, density, and semantic responsibilities and update only the color MLP using $I_0\cup I_1$.
State-1 rays that observe the moving link receive a larger photometric weight so they are not dominated by static or background pixels.
Candidate checkpoints are evaluated on fixed validation cameras at both endpoints and at intermediate articulation states, and four artifact measures are recorded: endpoint ghosting (rendered opacity outside the ground-truth foreground, relative to the foreground area), branch overlap (foreground pixels at intermediate states where more than one link branch is opaque), breakage (foreground area in small disconnected components), and semitransparency (foreground pixels with intermediate opacity).
A candidate is accepted only if it raises the state-1 PSNR, lowers the state-0 PSNR by no more than a fixed tolerance, and does not increase the summed artifact measures beyond a fixed tolerance. Otherwise the exact pre-refinement checkpoint is restored.

\FloatBarrier
\section{Results}
\subsection{Experimental Setup}
\label{sec:setup}
We evaluate ArtField on the public SAPIEN dataset \citep{xiangSAPIENSimulAtedPartBased2020a}, following the category-agnostic two-state setting used by Articulate Your NeRF \citep{dengArticulateYourNeRF2024}.
The SAPIEN evaluation contains six articulated-object categories (laptop, oven, stapler, fridge, blade, storage) with posed RGB observations at two endpoint configurations.
For multi-joint objects we use the public DTA dataset \citep{wengNeuralImplicitRepresentation2024} shared by ArtGS \citep{liuBuildingInteractableReplicas2024}.

Novel-view quality is measured with PSNR at both endpoints and reported as the average of the two.
Part segmentation is evaluated with mIoU over the background and the link classes against ground-truth part masks, averaged over both endpoints.
Articulation recovery is evaluated by the axis-direction error $e_d$ in degrees, the axis-position error $e_p$ of revolute joints as the distance between the recovered and the reference axis lines in scene units, the joint-state error $e_g$ in degrees for revolute and in scene units for prismatic joints, joint-type accuracy, and recovery success rate, where a joint counts as recovered when its axis-direction error is below $10^\circ$.

\begin{figure}[p]
	\centering
	\includegraphics[width=\linewidth]{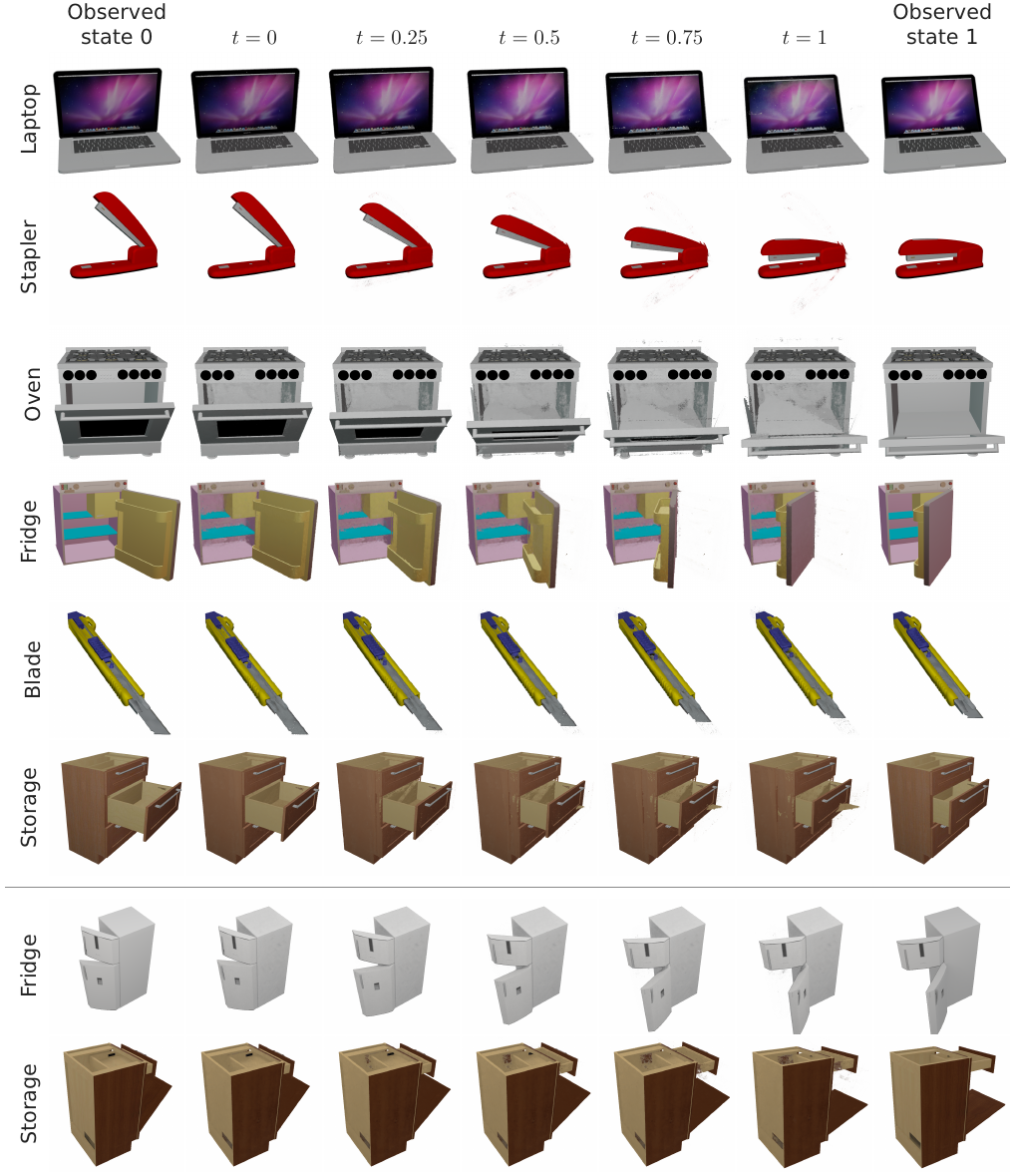}
	\caption{Qualitative results at the observed endpoints and at novel articulation states. Each row is one object. The outer columns show the observed test images at state~0 and state~1, and the inner columns show ArtField renderings from the same camera as the joint state is interpolated along the recovered screw motion ($\tau=0,0.25,0.5,0.75,1$). The rows above the line are the SAPIEN objects and the two rows below it are the DTA scenes.}
	\label{fig:results}
\end{figure}

\subsection{Overall Comparison}
We compare against PARIS \citep{liuPARISPartlevelReconstruction2023}, Articulate Your NeRF (AyN) \citep{dengArticulateYourNeRF2024}, ArtGS \citep{liuBuildingInteractableReplicas2024}, and GEAR \citep{liGEARGEometrymotionAlternating2026}.
AyN, ArtGS and GEAR are given the joint types as a prior, and GEAR additionally uses ground-truth depth and SAM masks, while our method uses posed RGB images only and recovers the joint type itself.
Table~\ref{tab:nvs_results} reports segmentation and novel-view quality on the SAPIEN dataset, and Table~\ref{tab:articulation_results} reports the corresponding articulation errors.

\begin{table}[!htbp]
	\centering
	\setlength{\tabcolsep}{3pt}%
	\caption{Quantitative evaluation of segmentation and novel view synthesis on the SAPIEN dataset. We report mIoU ($\uparrow$) and PSNR ($\uparrow$). PARIS, AyN, ArtGS and our method use posed RGB only. GEAR uses ground-truth depth and the joint type, so it is listed below the rule for reference and is not ranked. Best results among the remaining methods are in \textbf{bold}.}
	\label{tab:nvs_results}
	\begin{tabular}{@{}llcccccc@{}}
		\toprule
		Metric                          & Method                                           & Laptop         & Oven           & Stapler        & Fridge         & Blade          & Storage        \\
		\midrule
		\multirow{3}{*}{mIoU$\uparrow$} & PARIS \citep{liuPARISPartlevelReconstruction2023} & 0.97  & 0.95  & 0.96           & 0.98           & 0.76           & 0.94           \\
		                                & AyN \citep{dengArticulateYourNeRF2024}            & 0.97  & 0.96  & 0.98          & \textbf{0.99}  & 0.94          & 0.94  \\
		                                & \textbf{Ours}                                             & \textbf{0.98}          & \textbf{0.97}          & \textbf{0.98}          & 0.98           & \textbf{0.94}  & \textbf{0.96}           \\
		\midrule
		\multirow{5}{*}{PSNR$\uparrow$} & PARIS \citep{liuPARISPartlevelReconstruction2023} & 30.31          & 31.48          & 24.36          & 32.74          & 31.87          & 30.63          \\
		                                & AyN \citep{dengArticulateYourNeRF2024}            & 29.27          & 32.08          & 32.31 & 35.10          & 36.47          & 33.51 \\
		                                & ArtGS (RGB only) \citep{liuBuildingInteractableReplicas2024} & 24.95          & 24.47          & 26.81          & 26.56          & 34.58          & 29.06          \\
		                                & \textbf{Ours}                                             & \textbf{34.73} & \textbf{32.62} & \textbf{32.84} & \textbf{35.93} & \textbf{37.07} & \textbf{33.66} \\
		\cmidrule{2-8}
		                                & GEAR \citep{liGEARGEometrymotionAlternating2026} & 34.25 & 31.29 & 32.30 & 34.29 & 35.53 & 36.29 \\
		\bottomrule
	\end{tabular}
\end{table}
\begin{table}[!htbp]
	\centering
	\setlength{\tabcolsep}{3pt}%
	\caption{Quantitative evaluation of articulation estimation on the SAPIEN dataset. We report the axis-direction error $e_d$ (degrees), the axis-position error $e_p$ (line distance in scene units, revolute joints only), and the joint-state error $e_g$ (degrees for revolute joints, scene units for the prismatic blade and storage joints). Lower ($\downarrow$) is better. GEAR was run by us with depth and the joint type. It is listed below the rule for reference and is not ranked. Best results among the remaining methods are in \textbf{bold}.}
	\label{tab:articulation_results}
	\begin{tabular}{@{}llcccccc@{}}
		\toprule
		Metric                                                                        & Method                                           & Laptop        & Oven          & Stapler       & Fridge        & Blade         & Storage       \\
		\midrule
		\multirow{5}{*}{\begin{tabular}{@{}c@{}}Joint \\ Direction ($e_d$) \end{tabular}}     & PARIS \citep{liuPARISPartlevelReconstruction2023} & 0.68          & 1.04          & 2.42          & 0.81          & 8.58         & 0.34          \\
		                                                                              & AyN \citep{dengArticulateYourNeRF2024}            & 0.33          & 0.34          & 0.33          & 0.54          & 1.54          & 1.11          \\
		                                                                              & ArtGS (RGB only) \citep{liuBuildingInteractableReplicas2024} & 0.10 & 0.09 & 0.23 & 0.08 & 0.10          & 0.13 \\
		                                                                              & \textbf{Ours}                                             & \textbf{0.05} & \textbf{0.04} & \textbf{0.07} & \textbf{0.07} & \textbf{0.00} & \textbf{0.12} \\
		\cmidrule{2-8}
		                                                                              & GEAR \citep{liGEARGEometrymotionAlternating2026} & 0.02 & 0.01 & 0.02 & 0.02 & 0.02 & 0.01 \\
		\midrule
		\multirow{5}{*}{\begin{tabular}{@{}c@{}}Joint \\ Position ($e_p$) \end{tabular}}      & PARIS \citep{liuPARISPartlevelReconstruction2023} & 0.03 & 0.05          & 4.67          & 1.13          & -             & -             \\
		                                                                              & AyN \citep{dengArticulateYourNeRF2024}            & 0.02          & 0.01         & 0.02          & 0.01          & -             & -             \\
		                                                                              & ArtGS (RGB only) \citep{liuBuildingInteractableReplicas2024} & 0.02 & 0.02 & 0.01 & 0.02 & -             & -             \\
		                                                                              & \textbf{Ours}                                             & \textbf{0.01} & \textbf{0.01} & \textbf{0.01} & \textbf{0.01} & -             & -             \\
		\cmidrule{2-8}
		                                                                              & GEAR \citep{liGEARGEometrymotionAlternating2026} & 0.01 & 0.01 & 0.01 & 0.01 & - & - \\
		\midrule
		\multirow{5}{*}{\begin{tabular}{@{}c@{}}Joint \\ State ($e_g$) \end{tabular}} & PARIS \citep{liuPARISPartlevelReconstruction2023} & 0.03                  & 9.13          & 7.76        & 5.26         & 1.13          & 0.30          \\
		                                                                              & AyN \citep{dengArticulateYourNeRF2024}            & 0.25          & 0.35          & 0.29          & 0.60          & 0.01          & 0.02          \\
		                                                                              & ArtGS (RGB only) \citep{liuBuildingInteractableReplicas2024} & 0.07 & 0.04 & 0.03 & 0.07         & 0.02 & 0.01 \\
		                                                                              & \textbf{Ours}                                             & \textbf{0.03} & \textbf{0.03} & \textbf{0.02} & \textbf{0.07} & \textbf{0.01} & \textbf{0.01} \\
		\cmidrule{2-8}
		                                                                              & GEAR \citep{liGEARGEometrymotionAlternating2026} & 0.08 & 0.01 & 0.01 & 0.01 & 0.01 & 0.01 \\
		\bottomrule
	\end{tabular}
\end{table}

The qualitative comparisons in Figure~\ref{fig:results} show that ArtField preserves object appearance and part boundaries at both observed endpoints while producing coherent intermediate articulation states.
The single canonical field avoids visible seams between independently reconstructed parts, and the common depth sort maintains plausible occlusion when the moving link crosses the static link.

\begin{figure}[p]
	\centering
	\includegraphics[width=\linewidth]{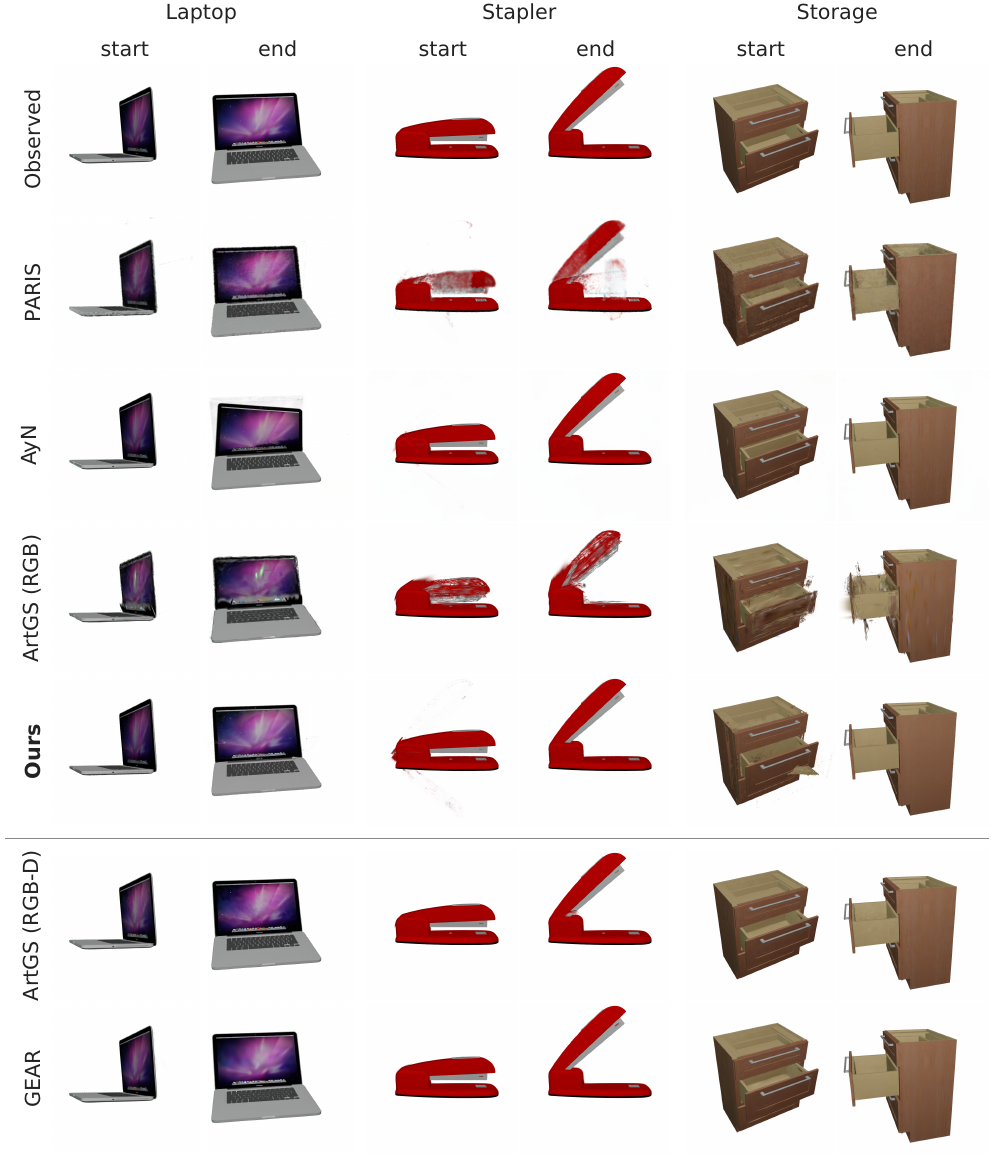}
	\caption{Qualitative comparison on three SAPIEN objects at the two observed configurations (start / end). All methods render the same held-out validation camera per column. PARIS, AyN and GEAR were run by us with their official code, and ArtGS (RGB) is the RGB-only variant reported in Tables~\ref{tab:nvs_results} and \ref{tab:articulation_results}. The rows below the horizontal line are shown for reference only, since their setting differs from ours: ArtGS (RGB-D) and GEAR additionally use ground-truth depth, and GEAR is also given the joint type. PARIS fails to separate the stapler's moving part, and its storage drawer stays near the start position (its recovered translation is $0.29$ units short).}
	\label{fig:comparison_single}
\end{figure}

ArtField successfully recovers both revolute and prismatic motions without using the joint type during training.
The recovered screw parameters align closely with the reference articulation and provide stable endpoint reconstruction as well as smooth interpolation.
On the SAPIEN dataset, ArtField is at least as accurate as RGB-only ArtGS, which is given the joint type, in axis direction, axis position, and joint state on every object, and renders better novel views from the same RGB observations, because the Gaussian-splatting baseline depends on its depth input for geometry.
Among the methods that use posed RGB only, ArtField has the best render quality, as evaluated in PSNR.
GEAR is listed for reference only, since it is given ground-truth depth and the joint type.
Even so, ArtField gets better rendering quality on most of the scenes, and reaches the same axes to within $0.12^\circ$ from RGB alone and without a type prior.
Figure~\ref{fig:comparison_single} shows the corresponding renderings: the RGB-only ArtGS reconstructs the moving part as a cloud of stretched Gaussians and PARIS fails on the stapler, whereas ArtField, AyN, GEAR and depth-supervised ArtGS recover the moving part cleanly.
The articulated endpoint is rendered from the same canonical field, so its PSNR is lower on the objects whose closed configuration hides surfaces that are only visible when open (oven, stapler, storage). This also lowers the mIoU at that endpoint, since the interior of the closed object is never observed.

\subsection{Multi-joint Dataset}
\begin{figure*}[tb]
	\centering
	\includegraphics[width=\linewidth]{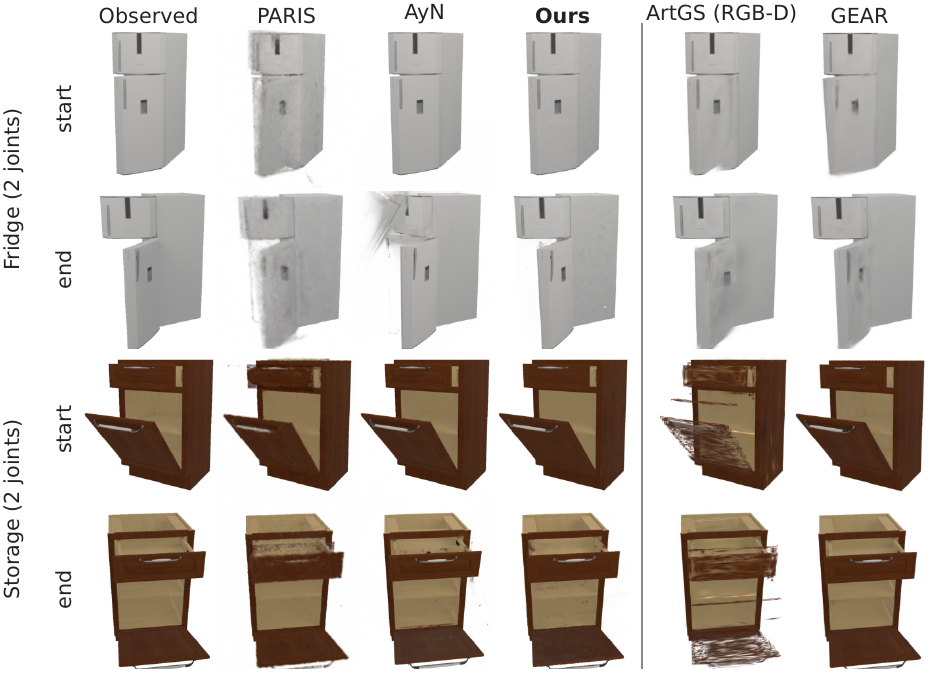}
	\caption{Qualitative comparison on the DTA scenes at the two observed configurations (start / end). Columns are methods and rows are scene and configuration. The start and end cameras of these scenes are not paired, so each row uses its own camera, and all methods are shown at the same training view. PARIS models a single moving part (the door). The columns right of the vertical line are shown for reference only, since their setting differs from ours: ArtGS (RGB-D) and GEAR use depth and the joint types. PARIS and AyN leave floaters around the fridge doors, ArtGS smears the storage drawer and door, while GEAR and ArtField reconstruct both moving parts cleanly.}
	\label{fig:comparison_multi}
\end{figure*}

Table~\ref{tab:multijoint_results} reports the articulation, rendering and segmentation results on the two DTA scenes, each of which contains multiple joints, and Figure~\ref{fig:comparison_multi} shows the corresponding renderings.
The two fridge doors share one hinge line and the moving parts touch each other, which breaks the clustering-based initialization of the Gaussian-splatting baselines: ArtGS places the second hinge $0.35$ units off its line and mis-estimates its motion by $35^\circ$, and AyN merges both doors into one cluster unless its clustering radius is reduced, after which the second door is still recovered $70^\circ$ off.
GEAR obtains accurate hinge lines on both scenes but is sensitive to the same initialization: on the fridge only one of three runs with different mask sources recovered both hinges, and Table~\ref{tab:multijoint_results} reports that run.
ArtField recovers both joints on both scenes to within $0.2^\circ$, including the prismatic drawer without a type prior, and gives the highest PSNR and mIoU on both scenes. The reference-only GEAR, which is given depth and the joint types, comes closest on the storage scene.

\begin{table}[tb]
	\centering
	\setlength{\tabcolsep}{3pt}
	\caption{Evaluation on the two DTA scenes. Axis direction is the mean angular error over both joints (degrees), axis position is the mean line distance of the revolute joints (scene units), and type accuracy counts correctly recovered joint types, where ``given'' marks methods that receive the joint types as input. PSNR is the average over the two endpoints (for AyN the canonical endpoint is rendered by its static NeRF). ArtGS and GEAR evaluate on all training views, the other methods on held-out views. PARIS is omitted because it models a single moving part. ArtGS and GEAR use depth and the joint types, GEAR additionally uses SAM masks. GEAR is listed below the rule for reference and is not ranked. mIoU is the four-class score against ground-truth part masks. ArtGS and GEAR do not output 2D part masks. Best results among the ranked methods are in \textbf{bold}.}
	\label{tab:multijoint_results}
	\begin{tabular}{@{}llccccc@{}}
		\toprule
		Scene & Method & Axis dir. & Axis pos. & Type acc. & PSNR & mIoU \\
		\midrule
		\multirow{4}{*}{\begin{tabular}{@{}l@{}}Fridge\\(2 revolute)\end{tabular}}
		 & AyN \citep{dengArticulateYourNeRF2024} & 36.26 & 0.246 & given & 35.00 & 0.55 \\
		 & ArtGS \citep{liuBuildingInteractableReplicas2024} & 1.01 & 0.175 & given & 31.53 & - \\
		 & \textbf{Ours} & \textbf{0.18} & \textbf{0.001} & 2/2 & \textbf{35.38} & \textbf{1.00} \\
		\cmidrule{2-7}
		 & GEAR \citep{liGEARGEometrymotionAlternating2026} & 1.33 & 0.004 & given & 32.26 & - \\
		\midrule
		\multirow{4}{*}{\begin{tabular}{@{}l@{}}Storage\\(1 rev. + 1 pris.)\end{tabular}}
		 & AyN \citep{dengArticulateYourNeRF2024} & 44.92 & 0.074 & given & 32.96 & 0.80 \\
		 & ArtGS \citep{liuBuildingInteractableReplicas2024} & 0.09 & 0.001         & given & 27.99 & - \\
		 & \textbf{Ours} & \textbf{0.02} & \textbf{0.001} & 2/2 & \textbf{35.66} & \textbf{0.98} \\
		\cmidrule{2-7}
		 & GEAR \citep{liGEARGEometrymotionAlternating2026} & 0.03 & 0.001 & given & 35.21 & - \\
		\bottomrule
	\end{tabular}
\end{table}

\subsection{Ablation Studies}
\subsubsection{Articulation Initialization}
We compare a coarse-to-fine grid search around the geometric seed, a joint-specific random Monte Carlo initialization, and the proposed geometry-seeded Monte Carlo search on the two DTA scenes.
Only the initialization stage is run, so every number is the raw output of the initializer before pose refinement. Each setting is evaluated on three independently trained stage-1 fields with two search seeds each (six trials per scene), and all settings use two search passes, the second re-scoring the retained hypotheses on freshly sampled rays.
A trial is a success when both joints satisfy the axis-direction criterion of Section~\ref{sec:setup}.

\begin{table}[!htbp]
	\centering
	\setlength{\tabcolsep}{3pt}
	\caption{Ablation of articulation initialization on the DTA scenes (fridge / storage). Axis direction and magnitude are the median errors over the six trials for the harder joint of each scene (the small upper door of the fridge and the storage door). Success counts trials in which both joints are recovered. Cost is the time of the search for both joints on one RTX~3090.}
	\label{tab:init_ablation}
	\begin{tabular}{@{}lccccc@{}}
		\toprule
		Initialization & Axis dir. ($^\circ$) & Magnitude ($^\circ$) & Succ. (fridge) & Succ. (storage) & Cost (s) \\
		\midrule
		Coarse-to-fine grid search & 12.3 / 10.7 & 21.7 / 2.4 & 0/6 & 1/6 & 44 / 71 \\
		Random Monte Carlo & 5.9 / 2.7 & 0.7 / 1.1 & 5/6 & 2/6 & 229 / 362 \\
		Geometry-seeded Monte Carlo & \textbf{4.9} / \textbf{2.0} & \textbf{0.8} / \textbf{1.0} & \textbf{6/6} & \textbf{6/6} & 239 / 365 \\
		\bottomrule
	\end{tabular}
\end{table}

Table~\ref{tab:init_ablation} summarizes the comparison.
The grid search spends its budget around the geometric seed and never recovers the small upper fridge door, whose contribution to the photometric score is dominated by the larger lower door.
Random Monte Carlo search improves robustness on the fridge but is unstable on the storage scene, where the prismatic drawer and the revolute door compete for the same hypotheses.
Seeding the same Monte Carlo schedule with surface-geometry candidates (contact-line axes and principal axes through the contact region) enters the correct motion basin in every trial on both scenes at essentially the same cost.

\subsubsection{Guarded Dual-state Refinement}
We compare three ways of finishing the pipeline after pose refinement for the runs reported in Tables~\ref{tab:nvs_results} and \ref{tab:multijoint_results}: no dual-state stage, an unguarded joint fine-tune that updates density and color from both endpoints, and the proposed guarded color-only update.
All three start from the same canonical field, articulation and semantic responsibilities of the final runs. The two refinement variants run the same 1000 steps and differ only in the parameter scope and in whether the quality guard is active.

\begin{table}[!htbp]
	\centering
	\setlength{\tabcolsep}{4pt}
	\caption{Ablation of dual-state appearance refinement, averaged over the six SAPIEN objects and the two DTA scenes. PSNR is measured on the test views of each endpoint. $\Delta$State-0 is the change of the canonical-endpoint PSNR with respect to the row without refinement (mean, worst object in parentheses). Accepted counts the objects for which the quality guard retains the update. For the unguarded fine-tune it counts the objects whose final field the same guard would have accepted.}
	\label{tab:refinement_ablation}
	\begin{tabular}{@{}lcccc@{}}
		\toprule
		Refinement & State-0 PSNR & State-1 PSNR & $\Delta$State-0 (dB) & Accepted \\
		\midrule
		Off & 36.25 & 31.94 & -- & -- \\
		Joint density/color fine-tune, no guard & 35.33 & \textbf{33.54} & $-0.92$ ($-3.10$) & 1/8 \\
		Guarded color-only & \textbf{36.30} & 32.08 & $+0.05$ ($-0.18$) & 4/8 \\
		\bottomrule
	\end{tabular}
\end{table}

Table~\ref{tab:refinement_ablation} shows the trade-off.
The unguarded fine-tune raises the articulated-endpoint PSNR by $1.6$~dB on average but lowers the canonical endpoint by $0.9$~dB on average, since density updates driven by the second state also move geometry that the first state had already fixed.
The guarded color-only update leaves the canonical endpoint at its unrefined quality on average and improves state 1 on the objects where it is accepted, while the rejected candidates are rolled back to the unrefined field.
The remaining gap to the unguarded row at state 1 reflects the color-only scope: surfaces that are visible only in the articulated state are recolored but not added.

\subsection{Agentic Part Evidence}
\label{sec:frontend}
\begin{figure*}[tb]
	\centering
	\includegraphics[width=\linewidth]{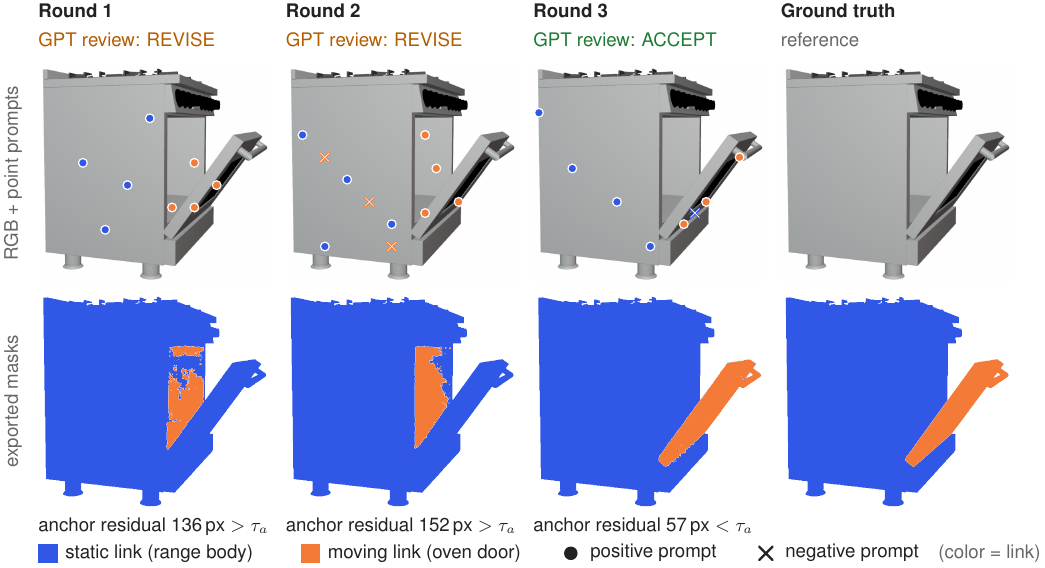}
	\caption{Iterative GPT--SAM3 refinement on one oven view.
		Columns are the three prompting rounds and the ground truth. The top row shows the image with the point prompts returned by GPT (circles positive, crosses negative, color~=~link), and the bottom row the composed part mask.
		\textbf{Round 1:} the body mask leaks into the open door slab and the door mask covers only part of the door.
		\textbf{Round 2:} the door mask shrinks to a disconnected strip and the body still leaks into the door region.
		\textbf{Round 3:} the prompts are re-anchored on the cabinet body and along the door, the two links are separated cleanly, and the view is accepted. The number under each column is the distance between the door-mask centroid and its reprojected cross-view anchor, against the threshold $\tau_a=90$\,px.}
	\label{fig:review_rounds}
\end{figure*}

We instantiate the three agent roles $A_{\mathrm{s}}$, $A_{\mathrm{p}}$, and $A_{\mathrm{v}}$ of Section~\ref{sec:semantic} with GPT (model \texttt{gpt-5.6-sol}) and the segmenter $S$ with SAM3 \citep{carionSAM3Segment}.
The front end has four settings, introduced in Figure~\ref{fig:sampipeline}: the number of context views $N_c$, the grid pitch $g$, the anchor threshold $\tau_a$, and the round budget $R_{\max}$.
We use $N_c=5$ views per state, which show the object from several sides while keeping the structure query to a single call.
The grid pitch is $g=56$\,px on $800\times800$ images for the first prompts, coarse enough that a returned cell lies safely inside its link, and $g=28$\,px for revisions, so that a re-prompt can reach thin or partially occluded parts.
The anchor threshold is $\tau_a=90$\,px, about $8\%$ of the image diagonal, which tolerates the centroid shift of a partially visible part but rejects a link mask that leaks into a neighboring link.
The round budget is $R_{\max}=3$, after which a view is excluded from supervision rather than re-prompted further.
The same values are used for every object.
Table~\ref{tab:agent_trace} lists the recorded tool trace of the front end on one view of the oven scene as an example, and Figure~\ref{fig:review_rounds} shows the three rounds on that view. The first two rounds are rejected because the body mask leaks into the door and the door mask stays disconnected, and the third round, with re-anchored prompts, brings the door centroid to within $\tau_a$ of its anchor and is accepted.
\begin{table}[tb]
	\centering
	\setlength{\tabcolsep}{4pt}
	\caption{Recorded tool trace of the front end on one view. Time is the duration of each GPT call (\texttt{gpt-5.6-sol}) or SAM3 pass on one RTX~3090. The structure context is queried once per state and shared by all views.}
	\label{tab:agent_trace}
	\begin{tabular}{@{}llrl@{}}
		\toprule
		Step & Call & Time (s) & Result \\
		\midrule
		Structure context & $A_{\mathrm{s}}$, 5 views of state 0 & 11.4 & category, parts \\
		 & $A_{\mathrm{s}}$, 5 views of state 1 & 28.6 & moving part = oven door, revolute joint \\
		Point prompts & $A_{\mathrm{p}}$, grid $g=56$\,px & 14.2 & 4 cells per link \\
		Segmentation & $S$, pass 1 & 0.3 & prompt-consistent candidate per link \\
		Anchor check & -- & -- & door centroid 136\,px from its anchor ($>\tau_a$): flagged \\
		Review 1 & $A_{\mathrm{v}}$, grid 28\,px & 27.1 & \textsc{revise}: body mask leaks into the door \\
		Segmentation & $S$, pass 2 & 0.3 & \\
		Review 2 & $A_{\mathrm{v}}$ & 32.1 & \textsc{revise}: door mask is a disconnected strip \\
		Segmentation & $S$, pass 3 & 0.3 & predicted IoU 0.91 / 0.82 \\
		Anchor check & -- & -- & residuals 70 / 57\,px ($<\tau_a$): pass \\
		Review 3 & $A_{\mathrm{v}}$ & 30.8 & \textsc{accept} \\
		Export & -- & -- & part mask frozen for training \\
		\bottomrule
	\end{tabular}
\end{table}

\section{Discussion}
The experiments confirm the central design decision of ArtField: one canonical field with a semantic responsibility head, combined with geometry-seeded type-free articulation recovery, recovers articulation at least as accurately as the per-part baselines that see the same posed RGB images and renders the best novel views among them.
The advantage grows with kinematic complexity.
On isolated single joints, ArtField reaches the accuracy of methods that are given the joint type, from RGB alone and without the prior.
On the DTA dataset, where the moving parts touch or share a hinge line, the clustering-based initialization of the Gaussian-splatting baseline ArtGS breaks down, whereas ArtField recovers both joints on both scenes to within $0.2^\circ$ and gives the highest PSNR and mIoU, ahead of baselines that additionally receive depth and the joint types.
The ablations locate this robustness in the initialization (Table~\ref{tab:init_ablation}): the same Monte Carlo schedule without geometric seeds fails on the storage scene, the grid search never leaves the basin of the larger fridge door, and the geometry-seeded search succeeds in all six trials on both scenes at the same cost.
The rendering gains come from the shared field itself, whose soft responsibility gating and common depth sort keep part boundaries continuous and occlusion consistent without per-part primitives.
Guarded color-only refinement adds endpoint quality on top of this while leaving the canonical endpoint unchanged on average (Table~\ref{tab:refinement_ablation}).

The semantic head is decoupled from how its part evidence is obtained, and the GPT--SAM3 agent shows what this decoupling buys.
A vision-language model names the rigid parts, drives a promptable segmenter with point prompts, and re-prompts the views that fail a multi-view consistency check, so part evidence is obtained without manual labels. On the oven the loop converges within three rounds.
The accepted part masks are frozen before training and unresolved views are excluded from supervision, so neither the renderer nor the pose optimizer depends on a language model, and the same semantic head accepts any part masks.
Open-vocabulary part knowledge therefore enters ArtField as one interchangeable source of evidence, and the single neural field lifts it into a consistent 3D semantic representation.

Three limitations remain.
First, surfaces that are occluded in the observed configurations are not reconstructed well. This is inherent to supervision from two states, and such surfaces account for the remaining gap between the canonical and the articulated endpoint.
Generative priors over shape and appearance could complete these regions where the photometric evidence is silent.
Second, the segmentation loop still needs up to three review rounds on difficult views. Reducing the number of rounds while raising the precision of the accepted masks is less a question of the models than of the harness around them: how the prompts are constructed, which verification signals are exposed to the reviewer, and how candidates are selected.
Third, illumination is not modeled. The field stores the radiance of the canonical state, so a moving part carries its baked shading and cast shadows with it, and the renderings look unnatural under large motions where lighting and shadows should change.

\section{Conclusion}
We presented ArtField, a framework for novel view and articulation synthesis of articulated objects from posed multi-view images of two endpoint configurations.
A single semantic-aware canonical field represents the whole object, and composite rendering with soft link responsibilities transforms its parts rigidly without any per-part network.
Part evidence comes from an interchangeable front end, instantiated as a vision-language agent that prompts SAM3, verifies the returned link masks by multi-view triangulation, re-prompts the failing views, and withholds unresolved views from supervision.
Articulation is recovered in $\mathrm{SE}(3)$ without a joint-type prior by geometry-seeded Monte Carlo search and gradient refinement, converted to a screw representation for joint reporting and motion interpolation, and followed by a guarded color-only refinement that cannot degrade the recovered geometry or motion.
On the SAPIEN dataset, ArtField matches the articulation accuracy of baselines that are given the joint type and renders the best novel views among methods that use posed RGB alone. On the DTA dataset it outperforms baselines that are given depth and the joint types.
Future work will complete occluded surfaces with generative priors, reduce the review rounds of the segmentation loop through better harness engineering, and model illumination so that shading and shadows follow the moving parts.

\FloatBarrier
\section*{Funding}
This work was supported by JST SPRING, Grant Number JPMJSP2108.

\bibliographystyle{Frontiers-Harvard}
\bibliography{myref}

\begin{thebibliography}{66}
\providecommand{\natexlab}[1]{#1}
\expandafter\ifx\csname urlstyle\endcsname\relax
  \providecommand{\doi}[1]{doi:\discretionary{}{}{}#1}\else
  \providecommand{\doi}{doi:\discretionary{}{}{}\begingroup
  \urlstyle{rm}\Url}\fi
\providecommand{\selectlanguage}[1]{\relax}
\providecommand{\bibAnnoteFile}[1]{%
  \IfFileExists{#1}{\begin{quotation}\noindent\textsc{Key:} #1\\
  \textsc{Annotation:}\ \input{#1}\end{quotation}}{}}
\providecommand{\bibAnnote}[2]{%
  \begin{quotation}\noindent\textsc{Key:} #1\\
  \textsc{Annotation:}\ #2\end{quotation}}

\bibitem[{Ashutosh et~al.(2025)Ashutosh, Gandelsman, Chen, Misra, and
  Girdhar}]{ashutoshLLMsCanSee2025}
Ashutosh, K., Gandelsman, Y., Chen, X., Misra, I., and Girdhar, R. (2025).
\newblock {{LLMs}} can see and hear without any training.
\newblock In \emph{Proceedings of the 42nd {{International Conference}} on
  {{Machine Learning}}} (PMLR), 1762--1776
\bibAnnoteFile{ashutoshLLMsCanSee2025}

\bibitem[{Cai et~al.(2025)Cai, Lei, He, Chen, Hao, and
  Wang}]{caiKnowledgeNeRFFewshot2025}
Cai, W., Lei, X., He, X., Chen, J.~L., Hao, Y., and Wang, Y. (2025).
\newblock Knowledge {{NeRF}}: {{Few-shot}} novel view synthesis for dynamic
  articulated objects.
\newblock \emph{Journal of Visual Communication and Image Representation} 112,
  104586.
\newblock \doi{10.1016/j.jvcir.2025.104586}
\bibAnnoteFile{caiKnowledgeNeRFFewshot2025}

\bibitem[{Carion et~al.(2026)Carion, Gustafson, Hu, Debnath, Hu, Suris
  et~al.}]{carionSAM3Segment}
Carion, N., Gustafson, L., Hu, Y.-T., Debnath, S., Hu, R., Suris, D., et~al.
  (2026).
\newblock {{SAM}} 3: {{Segment Anything}} with {{Concepts}}.
\newblock In \emph{The Fourteenth International Conference on Learning
  Representations (ICLR)}
\bibAnnoteFile{carionSAM3Segment}

\bibitem[{Cen et~al.(2025)Cen, Fang, Yang, Xie, Zhang, Shen
  et~al.}]{cenSegmentAny3D2025}
Cen, J., Fang, J., Yang, C., Xie, L., Zhang, X., Shen, W., et~al. (2025).
\newblock Segment {{Any 3D Gaussians}}.
\newblock In \emph{{{AAAI-25}}, {{Sponsored}} by the {{Association}} for the
  {{Advancement}} of {{Artificial Intelligence}}, {{February}} 25 - {{March}}
  4, 2025, {{Philadelphia}}, {{PA}}, {{USA}}}, eds. T.~Walsh, J.~Shah, and
  Z.~Kolter (AAAI Press), 1971--1979.
\newblock \doi{10.1609/AAAI.V39I2.32193}
\bibAnnoteFile{cenSegmentAny3D2025}

\bibitem[{Chen et~al.(2022)Chen, Xu, Geiger, Yu, and
  Su}]{chenTensoRFTensorialRadiance2022}
Chen, A., Xu, Z., Geiger, A., Yu, J., and Su, H. (2022).
\newblock {{TensoRF}}: {{Tensorial Radiance Fields}}.
\newblock In \emph{Computer {{Vision}} -- {{ECCV}} 2022}, eds. S.~Avidan,
  G.~Brostow, M.~Ciss{\'e}, G.~M. Farinella, and T.~Hassner (Cham: Springer
  Nature Switzerland), 333--350.
\newblock \doi{10.1007/978-3-031-19824-3_20}
\bibAnnoteFile{chenTensoRFTensorialRadiance2022}

\bibitem[{Chen et~al.(2025)Chen, Cao, Li, Li, and
  Ma}]{chenG2SDFGeometryGuidedNeural2025}
Chen, K., Cao, J., Li, Y., Li, H., and Ma, J. (2025).
\newblock G2-{{SDF}}: {{Geometry-Guided Neural Signed Distance Fields}} for
  {{Scalable}} and {{Detailed Reconstruction}}.
\newblock \emph{IEEE Robotics and Automation Letters} 10, 8498--8505.
\newblock \doi{10.1109/LRA.2025.3585381}
\bibAnnoteFile{chenG2SDFGeometryGuidedNeural2025}

\bibitem[{Chen et~al.(2023)Chen, Zhang, Zeng, Zhang, Zhu, and
  Zhao}]{chenShikraUnleashingMultimodal2023}
Chen, K., Zhang, Z., Zeng, W., Zhang, R., Zhu, F., and Zhao, R. (2023).
\newblock Shikra: {{Unleashing Multimodal LLM}}'s {{Referential Dialogue
  Magic}}.
\newblock \emph{arXiv preprint arXiv:2306.15195}
\bibAnnoteFile{chenShikraUnleashingMultimodal2023}

\bibitem[{Chen et~al.(2024)Chen, Walsman, Memmel, Mo, Fang, Vemuri
  et~al.}]{chenURDFormerPipelineConstructing2024}
Chen, Z., Walsman, A., Memmel, M., Mo, K., Fang, A., Vemuri, K., et~al. (2024).
\newblock {{URDFormer}}: {{A Pipeline}} for {{Constructing Articulated
  Simulation Environments}} from {{Real-World Images}}.
\newblock In \emph{Robotics: Science and Systems XX} (Delft, Netherlands).
\newblock \doi{10.15607/RSS.2024.XX.124}
\bibAnnoteFile{chenURDFormerPipelineConstructing2024}

\bibitem[{Dai et~al.(2025)Dai, Wong, Jiang, Wang, Gokmen, Zhang
  et~al.}]{daiAutomatedCreationDigital2025}
Dai, T., Wong, J., Jiang, Y., Wang, C., Gokmen, C., Zhang, R., et~al. (2025).
\newblock Automated {{Creation}} of {{Digital Cousins}} for {{Robust Policy
  Learning}}.
\newblock In \emph{Proceedings of {{The}} 8th {{Conference}} on {{Robot
  Learning}}} (PMLR), 4912--4943
\bibAnnoteFile{daiAutomatedCreationDigital2025}

\bibitem[{Deng et~al.(2024)Deng, Subr, and Bilen}]{dengArticulateYourNeRF2024}
Deng, J., Subr, K., and Bilen, H. (2024).
\newblock Articulate your {{NeRF}}: {{Unsupervised}} articulated object
  modeling via conditional view synthesis.
\newblock \emph{Advances in Neural Information Processing Systems} 37,
  119717--119741.
\newblock \doi{10.52202/079017-3804}
\bibAnnoteFile{dengArticulateYourNeRF2024}

\bibitem[{{Fridovich-Keil} et~al.(2023){Fridovich-Keil}, Meanti, Warburg,
  Recht, and Kanazawa}]{fridovich-keilKPlanesExplicitRadiance2023}
{Fridovich-Keil}, S., Meanti, G., Warburg, F.~R., Recht, B., and Kanazawa, A.
  (2023).
\newblock K-{{Planes}}: {{Explicit Radiance Fields}} in {{Space}}, {{Time}},
  and {{Appearance}}.
\newblock In \emph{{{IEEE}}/{{CVF Conference}} on {{Computer Vision}} and
  {{Pattern Recognition}}, {{CVPR}} 2023, {{Vancouver}}, {{BC}}, {{Canada}},
  {{June}} 17-24, 2023} (IEEE), 12479--12488.
\newblock \doi{10.1109/CVPR52729.2023.01201}
\bibAnnoteFile{fridovich-keilKPlanesExplicitRadiance2023}

\bibitem[{Fu et~al.(2024)Fu, Ishikawa, Sato, and
  Oishi}]{fuCAPTCategorylevelArticulation2024}
Fu, L., Ishikawa, R., Sato, Y., and Oishi, T. (2024).
\newblock {{CAPT}}: {{Category-level Articulation Estimation}} from a {{Single
  Point Cloud Using Transformer}}.
\newblock In \emph{2024 {{IEEE International Conference}} on {{Robotics}} and
  {{Automation}} ({{ICRA}})}. 751--757.
\newblock \doi{10.1109/ICRA57147.2024.10611073}
\bibAnnoteFile{fuCAPTCategorylevelArticulation2024}

\bibitem[{Gielisse and {van Gemert}(2025)}]{gielisseEndtoEndImplicitNeural2025}
Gielisse, A. and {van Gemert}, J. (2025).
\newblock End-to-{{End Implicit Neural Representations}} for
  {{Classification}}.
\newblock In \emph{Proceedings of the {{IEEE}}/{{CVF Conference}} on {{Computer
  Vision}} and {{Pattern Recognition}}}. 18728--18737
\bibAnnoteFile{gielisseEndtoEndImplicitNeural2025}

\bibitem[{Gopal et~al.(2025)Gopal, Dabral, Golyanik, and
  Theobalt}]{gopalBetsuBetsuMultiViewSeparable2025}
Gopal, S., Dabral, R., Golyanik, V., and Theobalt, C. (2025).
\newblock Betsu-{{Betsu}}: {{Multi-View Separable 3D Reconstruction}} of {{Two
  Interacting Objects}}.
\newblock In \emph{2025 {{International Conference}} on {{3D Vision}}
  ({{3DV}})} (Singapore, Singapore: IEEE), 1160--1176.
\newblock \doi{10.1109/3DV66043.2025.00111}
\bibAnnoteFile{gopalBetsuBetsuMultiViewSeparable2025}

\bibitem[{Guo et~al.(2025)Guo, Xin, Liu, Xu, Liu, and
  Hu}]{guoArticulatedGSSelfsupervisedDigital2025}
Guo, J., Xin, Y., Liu, G., Xu, K., Liu, L., and Hu, R. (2025).
\newblock {{ArticulatedGS}}: {{Self-supervised Digital Twin Modeling}} of
  {{Articulated Objects}} using {{3D Gaussian Splatting}}.
\newblock In \emph{2025 {{IEEE}}/{{CVF Conference}} on {{Computer Vision}} and
  {{Pattern Recognition}} ({{CVPR}})} (Nashville, TN, USA: IEEE), 27144--27153.
\newblock \doi{10.1109/CVPR52734.2025.02528}
\bibAnnoteFile{guoArticulatedGSSelfsupervisedDigital2025}

\bibitem[{Hartanto et~al.(2020)Hartanto, Ishikawa, Roxas, and
  Oishi}]{hartantoHandMotionguidedArticulationSegmentation2020}
Hartanto, R.~S., Ishikawa, R., Roxas, M., and Oishi, T. (2020).
\newblock Hand-{{Motion-guided Articulation}} and {{Segmentation Estimation}}.
\newblock In \emph{2020 29th {{IEEE International Conference}} on {{Robot}} and
  {{Human Interactive Communication}} ({{RO-MAN}})} (IEEE), 807--813.
\newblock \doi{10.1109/RO-MAN47096.2020.9223433}
\bibAnnoteFile{hartantoHandMotionguidedArticulationSegmentation2020}

\bibitem[{Heppert et~al.(2023)Heppert, Irshad, Zakharov, Liu, Ambrus, Bohg
  et~al.}]{heppertCARTOCategoryJoint2023}
Heppert, N., Irshad, M.~Z., Zakharov, S., Liu, K., Ambrus, R.~A., Bohg, J.,
  et~al. (2023).
\newblock {{CARTO}}: {{Category}} and {{Joint Agnostic Reconstruction}} of
  {{ARTiculated Objects}}.
\newblock In \emph{2023 {{IEEE}}/{{CVF Conference}} on {{Computer Vision}} and
  {{Pattern Recognition}} ({{CVPR}})} (Vancouver, BC, Canada: IEEE),
  21201--21210.
\newblock \doi{10.1109/CVPR52729.2023.02031}
\bibAnnoteFile{heppertCARTOCategoryJoint2023}

\bibitem[{Hong et~al.(2023)Hong, Zhen, Chen, Zheng, Du, Chen
  et~al.}]{hong3DLLMInjecting3D2023}
Hong, Y., Zhen, H., Chen, P., Zheng, S., Du, Y., Chen, Z., et~al. (2023).
\newblock {{3D-LLM}}: {{Injecting}} the {{3D World}} into {{Large Language
  Models}}.
\newblock In \emph{Advances in Neural Information Processing Systems} (Curran
  Associates, Inc.), vol.~36, 20482--20494.
\newblock \doi{10.52202/075280-0900}
\bibAnnoteFile{hong3DLLMInjecting3D2023}

\bibitem[{Hsu(2023)}]{hsuBuildingDigitalTwins2023}
Hsu, C.-C. (2023).
\newblock \emph{Building Digital Twins of Articulated Objects and Scenes
  through Interactive Perception}.
\newblock Master's thesis, The University of Texas at Austin
\bibAnnoteFile{hsuBuildingDigitalTwins2023}

\bibitem[{Huang et~al.(2025)Huang, Chang, Liu, Zhu, Dong, Gao
  et~al.}]{huangA3VLMActionableArticulationAware2024}
Huang, S., Chang, H., Liu, Y., Zhu, Y., Dong, H., Gao, P., et~al. (2025).
\newblock {{A3VLM}}: {{Actionable Articulation-Aware Vision Language Model}}.
\newblock In \emph{Proceedings of The 8th Conference on Robot Learning} (PMLR),
  vol. 270, 1675--1690
\bibAnnoteFile{huangA3VLMActionableArticulationAware2024}

\bibitem[{Jiang et~al.(2025{\natexlab{a}})Jiang, Hsu, Zhang, Yu, Wang, and
  Li}]{jiangPhysTwinPhysicsInformedReconstruction2025}
Jiang, H., Hsu, H.-Y., Zhang, K., Yu, H.-N., Wang, S., and Li, Y.
  (2025{\natexlab{a}}).
\newblock {{PhysTwin}}: {{Physics-Informed Reconstruction}} and {{Simulation}}
  of {{Deformable Objects}} from {{Videos}}.
\newblock In \emph{Proceedings of the IEEE/CVF International Conference on
  Computer Vision (ICCV)}. 7219--7230
\bibAnnoteFile{jiangPhysTwinPhysicsInformedReconstruction2025}

\bibitem[{Jiang et~al.(2025{\natexlab{b}})Jiang, Guan, Ma, Xu, Meng, Chen
  et~al.}]{jiangDexSim2Real2BuildingExplicit2025}
Jiang, T., Guan, Y., Ma, L., Xu, J., Meng, J., Chen, W., et~al.
  (2025{\natexlab{b}}).
\newblock {{DexSim2Real}}$^2$: {{Building Explicit World Model}} for {{Precise
  Articulated Object Dexterous Manipulation}}.
\newblock \emph{IEEE Transactions on Robotics} ,
  1--20\doi{10.1109/TRO.2025.3584504}
\bibAnnoteFile{jiangDexSim2Real2BuildingExplicit2025}

\bibitem[{Kerbl et~al.(2023)Kerbl, Kopanas, Leimkuehler, and
  Drettakis}]{kerbl3DGaussianSplatting2023a}
Kerbl, B., Kopanas, G., Leimkuehler, T., and Drettakis, G. (2023).
\newblock {{3D Gaussian Splatting}} for {{Real-Time Radiance Field Rendering}}.
\newblock \emph{ACM Trans. Graph.} 42, 139:1--139:14.
\newblock \doi{10.1145/3592433}
\bibAnnoteFile{kerbl3DGaussianSplatting2023a}

\bibitem[{Kerr et~al.(2025)Kerr, Kim, Wu, Yi, Wang, Goldberg
  et~al.}]{kerrRobotSeeRobot2024}
Kerr, J., Kim, C.~M., Wu, M., Yi, B., Wang, Q., Goldberg, K., et~al. (2025).
\newblock Robot {{See Robot Do}}: {{Imitating Articulated Object Manipulation}}
  with {{Monocular 4D Reconstruction}}.
\newblock In \emph{Proceedings of The 8th Conference on Robot Learning} (PMLR),
  vol. 270, 587--603
\bibAnnoteFile{kerrRobotSeeRobot2024}

\bibitem[{Lewis et~al.(2025)Lewis, Chandra, Gao, and
  Jenkins}]{lewisSPLATARTArticulatedGaussian2025}
Lewis, S., Chandra, V., Gao, T., and Jenkins, O.~C. (2025).
\newblock {{SPLATART}}: {{Articulated Gaussian Splatting}} with {{Estimated
  Object Structure}}.
\newblock In \emph{2025 {{IEEE}}/{{RSJ International Conference}} on
  {{Intelligent Robots}} and {{Systems}} ({{IROS}})} (Hangzhou, China: IEEE),
  4248--4255.
\newblock \doi{10.1109/IROS60139.2025.11246266}
\bibAnnoteFile{lewisSPLATARTArticulatedGaussian2025}

\bibitem[{Li et~al.(2026)Li, Fu, Wang, and
  Chen}]{liGEARGEometrymotionAlternating2026}
Li, J., Fu, B., Wang, R., and Chen, X. (2026).
\newblock {{GEAR}}: {{GEometry}}-motion {{Alternating Refinement}} for
  {{Articulated Object Modeling}} with {{Gaussian Splatting}}.
\newblock In \emph{Proceedings of the {{IEEE}}/{{CVF Conference}} on {{Computer
  Vision}} and {{Pattern Recognition}} ({{CVPR}})}.
\newblock \doi{10.48550/arXiv.2604.07728}.
\newblock ArXiv:2604.07728
\bibAnnoteFile{liGEARGEometrymotionAlternating2026}

\bibitem[{Li et~al.(2025{\natexlab{a}})Li, Guo, Deng, Zhou, Ren, and
  Wang}]{liDDNSLAMRealTime2025}
Li, M., Guo, Z., Deng, T., Zhou, Y., Ren, Y., and Wang, H.
  (2025{\natexlab{a}}).
\newblock {{DDN-SLAM}}: {{Real Time Dense Dynamic Neural Implicit SLAM}}.
\newblock \emph{IEEE Robotics and Automation Letters} 10, 4300--4307.
\newblock \doi{10.1109/LRA.2025.3546130}
\bibAnnoteFile{liDDNSLAMRealTime2025}

\bibitem[{Li et~al.(2023)Li, Gao, Tancik, and
  Kanazawa}]{liNerfAccEfficientSampling2023}
Li, R., Gao, H., Tancik, M., and Kanazawa, A. (2023).
\newblock {{NerfAcc}}: {{Efficient Sampling Accelerates NeRFs}}.
\newblock In \emph{Proceedings of the {{IEEE}}/{{CVF International Conference}}
  on {{Computer Vision}}}. 18537--18546
\bibAnnoteFile{liNerfAccEfficientSampling2023}

\bibitem[{Li et~al.(2025{\natexlab{b}})Li, Bai, Zhang, Wu, Xu, Li
  et~al.}]{liURDFAnythingConstructingArticulated2025}
Li, Z., Bai, X., Zhang, J., Wu, Z., Xu, C., Li, Y., et~al.
  (2025{\natexlab{b}}).
\newblock {{URDF-Anything}}: {{Constructing Articulated Objects}} with {{3D
  Multimodal Language Model}}.
\newblock In \emph{Advances in Neural Information Processing Systems}. vol.~38
\bibAnnoteFile{liURDFAnythingConstructingArticulated2025}

\bibitem[{Lin et~al.(2025)Lin, Zhang, Lee, Ning, Goldfeder, and
  Lipson}]{linAutoURDFUnsupervisedRobot2025a}
Lin, J., Zhang, L., Lee, K., Ning, J., Goldfeder, J., and Lipson, H. (2025).
\newblock {{AutoURDF}}: {{Unsupervised Robot Modeling}} from {{Point Cloud
  Frames Using Cluster Registration}}.
\newblock In \emph{Proceedings of the {{IEEE}}/{{CVF Conference}} on {{Computer
  Vision}} and {{Pattern Recognition}}}. 27628--27637
\bibAnnoteFile{linAutoURDFUnsupervisedRobot2025a}

\bibitem[{Liu et~al.(2023{\natexlab{a}})Liu, Sun, Huang, Ma, Guo, Yi
  et~al.}]{liuSemiWeaklySupervisedObject2023}
Liu, G., Sun, Q., Huang, H., Ma, C., Guo, Y., Yi, L., et~al.
  (2023{\natexlab{a}}).
\newblock Semi-{{Weakly Supervised Object Kinematic Motion Prediction}}.
\newblock In \emph{Proceedings of the {{IEEE}}/{{CVF Conference}} on {{Computer
  Vision}} and {{Pattern Recognition}}}. 21726--21735
\bibAnnoteFile{liuSemiWeaklySupervisedObject2023}

\bibitem[{Liu et~al.(2023{\natexlab{b}})Liu, {Mahdavi-Amiri}, and
  Savva}]{liuPARISPartlevelReconstruction2023}
Liu, J., {Mahdavi-Amiri}, A., and Savva, M. (2023{\natexlab{b}}).
\newblock {{PARIS}}: {{Part-level Reconstruction}} and {{Motion Analysis}} for
  {{Articulated Objects}}.
\newblock In \emph{2023 {{IEEE}}/{{CVF International Conference}} on {{Computer
  Vision}} ({{ICCV}})} (Paris, France: IEEE), 352--363.
\newblock \doi{10.1109/ICCV51070.2023.00039}
\bibAnnoteFile{liuPARISPartlevelReconstruction2023}

\bibitem[{Liu et~al.(2025{\natexlab{a}})Liu, Canberk, Song, and
  Vondrick}]{liuDifferentiableRobotRendering2024}
Liu, R., Canberk, A., Song, S., and Vondrick, C. (2025{\natexlab{a}}).
\newblock Differentiable {{Robot Rendering}}.
\newblock In \emph{Proceedings of The 8th Conference on Robot Learning} (PMLR),
  vol. 270, 117--129
\bibAnnoteFile{liuDifferentiableRobotRendering2024}

\bibitem[{Liu et~al.(2025{\natexlab{b}})Liu, Jia, Lu, Ni, Zhu, and
  Huang}]{liuBuildingInteractableReplicas2024}
Liu, Y., Jia, B., Lu, R., Ni, J., Zhu, S.-C., and Huang, S.
  (2025{\natexlab{b}}).
\newblock Building {{Interactable Replicas}} of {{Complex Articulated Objects}}
  via {{Gaussian Splatting}}.
\newblock In \emph{The {{Thirteenth International Conference}} on {{Learning
  Representations}}}
\bibAnnoteFile{liuBuildingInteractableReplicas2024}

\bibitem[{Lou et~al.(2025)Lou, Liu, Pan, Geng, Chen, Ma
  et~al.}]{louRoboGSPhysicsConsistent2025}
Lou, H., Liu, Y., Pan, Y., Geng, Y., Chen, J., Ma, W., et~al. (2025).
\newblock Robo-{{GS}}: {{A Physics Consistent Spatial-Temporal Model}} for
  {{Robotic Arm}} with {{Hybrid Representation}}.
\newblock In \emph{2025 {{IEEE International Conference}} on {{Robotics}} and
  {{Automation}} ({{ICRA}})} (Atlanta, GA, USA: IEEE), 15379--15386.
\newblock \doi{10.1109/ICRA55743.2025.11128786}
\bibAnnoteFile{louRoboGSPhysicsConsistent2025}

\bibitem[{Luo et~al.(2025)Luo, Geng, Deng, Li, Wang, Jia
  et~al.}]{luoPhysPartPhysicallyPlausible2025a}
Luo, R., Geng, H., Deng, C., Li, P., Wang, Z., Jia, B., et~al. (2025).
\newblock {{PhysPart}}: {{Physically Plausible Part Completion}} for
  {{Interactable Objects}}.
\newblock In \emph{2025 {{IEEE International Conference}} on {{Robotics}} and
  {{Automation}} ({{ICRA}})}. 12386--12393.
\newblock \doi{10.1109/ICRA55743.2025.11127496}
\bibAnnoteFile{luoPhysPartPhysicallyPlausible2025a}

\bibitem[{Mai et~al.(2023)Mai, Chen, Li, Qian, Elhoseiny, and
  Ghanem}]{maiLLMRoboticBrain2023}
Mai, J., Chen, J., Li, B., Qian, G., Elhoseiny, M., and Ghanem, B. (2023).
\newblock {{LLM}} as {{A Robotic Brain}}: {{Unifying Egocentric Memory}} and
  {{Control}}.
\newblock \emph{arXiv preprint arXiv:2304.09349}
  \doi{10.48550/arXiv.2304.09349}
\bibAnnoteFile{maiLLMRoboticBrain2023}

\bibitem[{Mandi et~al.(2025)Mandi, Weng, Bauer, and
  Song}]{mandiReal2CodeReconstructArticulated2024}
Mandi, Z., Weng, Y., Bauer, D., and Song, S. (2025).
\newblock {{Real2Code}}: {{Reconstruct Articulated Objects}} via {{Code
  Generation}}.
\newblock In \emph{The Thirteenth International Conference on Learning
  Representations (ICLR)}
\bibAnnoteFile{mandiReal2CodeReconstructArticulated2024}

\bibitem[{Mildenhall et~al.(2021)Mildenhall, Srinivasan, Tancik, Barron,
  Ramamoorthi, and Ng}]{mildenhallNeRFRepresentingScenes2021}
Mildenhall, B., Srinivasan, P.~P., Tancik, M., Barron, J.~T., Ramamoorthi, R.,
  and Ng, R. (2021).
\newblock {{NeRF}}: Representing scenes as neural radiance fields for view
  synthesis.
\newblock \emph{Commun. ACM} 65, 99--106.
\newblock \doi{10.1145/3503250}
\bibAnnoteFile{mildenhallNeRFRepresentingScenes2021}

\bibitem[{Mu et~al.(2021)Mu, Qiu, Kortylewski, Yuille, Vasconcelos, and
  Wang}]{muASDFLearningDisentangled2021}
Mu, J., Qiu, W., Kortylewski, A., Yuille, A.~L., Vasconcelos, N., and Wang, X.
  (2021).
\newblock A-{{SDF}}: {{Learning Disentangled Signed Distance Functions}} for
  {{Articulated Shape Representation}}.
\newblock In \emph{2021 {{IEEE}}/{{CVF International Conference}} on {{Computer
  Vision}}, {{ICCV}} 2021, {{Montreal}}, {{QC}}, {{Canada}}, {{October}} 10-17,
  2021} (IEEE), 12981--12991.
\newblock \doi{10.1109/ICCV48922.2021.01276}
\bibAnnoteFile{muASDFLearningDisentangled2021}

\bibitem[{M{\"u}ller et~al.(2022)M{\"u}ller, Evans, Schied, and
  Keller}]{mullerInstantNeuralGraphics2022}
M{\"u}ller, T., Evans, A., Schied, C., and Keller, A. (2022).
\newblock Instant neural graphics primitives with a multiresolution hash
  encoding.
\newblock \emph{ACM Transactions on Graphics} 41, 102:1--102:15.
\newblock \doi{10.1145/3528223.3530127}
\bibAnnoteFile{mullerInstantNeuralGraphics2022}

\bibitem[{OpenAI et~al.(2024)OpenAI, Achiam, Adler, Agarwal, Ahmad, Akkaya
  et~al.}]{openaiGPT4TechnicalReport2024a}
OpenAI, Achiam, J., Adler, S., Agarwal, S., Ahmad, L., Akkaya, I., et~al.
  (2024).
\newblock {{GPT-4 Technical Report}}.
\newblock \emph{arXiv preprint arXiv:2303.08774}
  \doi{10.48550/arXiv.2303.08774}
\bibAnnoteFile{openaiGPT4TechnicalReport2024a}

\bibitem[{Ravi et~al.(2025)Ravi, Gabeur, Hu, Hu, Ryali, Ma
  et~al.}]{raviSAM2Segment}
Ravi, N., Gabeur, V., Hu, Y.-T., Hu, R., Ryali, C., Ma, T., et~al. (2025).
\newblock {{SAM}} 2: {{Segment Anything}} in {{Images}} and {{Videos}}.
\newblock In \emph{The Thirteenth International Conference on Learning
  Representations (ICLR)}
\bibAnnoteFile{raviSAM2Segment}

\bibitem[{Schick et~al.(2023)Schick, {Dwivedi-Yu}, Dessi, Raileanu, Lomeli,
  Hambro et~al.}]{schickToolformerLanguageModels2023}
Schick, T., {Dwivedi-Yu}, J., Dessi, R., Raileanu, R., Lomeli, M., Hambro, E.,
  et~al. (2023).
\newblock Toolformer: {{Language Models Can Teach Themselves}} to {{Use
  Tools}}.
\newblock \emph{Advances in Neural Information Processing Systems} 36,
  68539--68551
\bibAnnoteFile{schickToolformerLanguageModels2023}

\bibitem[{Shen et~al.(2026)Shen, Zhang, Li, Yang, Huang, Zhang
  et~al.}]{shenGaussianArtUnifiedModeling2025}
Shen, L., Zhang, S., Li, H., Yang, P., Huang, Z., Zhang, Z., et~al. (2026).
\newblock {{GaussianArt}}: {{Unified Modeling}} of {{Geometry}} and {{Motion}}
  for {{Articulated Objects}}.
\newblock In \emph{2026 International Conference on 3D Vision (3DV)}
  (Vancouver, BC, Canada: IEEE), 384--395.
\newblock \doi{10.1109/3DV69130.2026.00043}
\bibAnnoteFile{shenGaussianArtUnifiedModeling2025}

\bibitem[{Shen et~al.(2020)Shen, Zhang, Huang, Wei, and
  Zhang}]{shen3DRotationEquivariantQuaternionNeural2020}
Shen, W., Zhang, B., Huang, S., Wei, Z., and Zhang, Q. (2020).
\newblock {{3D-Rotation-Equivariant Quaternion Neural Networks}}.
\newblock In \emph{Computer {{Vision}} -- {{ECCV}} 2020}, eds. A.~Vedaldi,
  H.~Bischof, T.~Brox, and J.-M. Frahm (Cham: Springer International
  Publishing), 531--547.
\newblock \doi{10.1007/978-3-030-58565-5_32}
\bibAnnoteFile{shen3DRotationEquivariantQuaternionNeural2020}

\bibitem[{Snell et~al.(2025)Snell, Lee, Xu, and
  Kumar}]{snellScalingLLMTestTime2024}
Snell, C., Lee, J., Xu, K., and Kumar, A. (2025).
\newblock Scaling {{LLM Test-Time Compute Optimally Can}} be {{More Effective}}
  than {{Scaling Parameters}} for {{Reasoning}}.
\newblock In \emph{The Thirteenth International Conference on Learning
  Representations (ICLR)}
\bibAnnoteFile{snellScalingLLMTestTime2024}

\bibitem[{Song et~al.(2024)Song, Wei, Foo, Lin, and
  Liu}]{songREACTOReconstructingArticulated2024a}
Song, C., Wei, J., Foo, C.~S., Lin, G., and Liu, F. (2024).
\newblock {{REACTO}}: {{Reconstructing Articulated Objects}} from a {{Single
  Video}}.
\newblock In \emph{Proceedings of the {{IEEE}}/{{CVF Conference}} on {{Computer
  Vision}} and {{Pattern Recognition}}}. 5384--5395
\bibAnnoteFile{songREACTOReconstructingArticulated2024a}

\bibitem[{Swaminathan et~al.(2025)Swaminathan, Gupta, Gupta, Maiya, Agarwal,
  and Shrivastava}]{swaminathanLEIALatentViewInvariant2025}
Swaminathan, A., Gupta, A., Gupta, K., Maiya, S.~R., Agarwal, V., and
  Shrivastava, A. (2025).
\newblock {{LEIA}}: {{Latent View-Invariant Embeddings}} for~{{Implicit 3D
  Articulation}}.
\newblock In \emph{Computer {{Vision}} -- {{ECCV}} 2024}, eds. A.~Leonardis,
  E.~Ricci, S.~Roth, O.~Russakovsky, T.~Sattler, and G.~Varol (Cham: Springer
  Nature Switzerland), 210--227.
\newblock \doi{10.1007/978-3-031-72640-8_12}
\bibAnnoteFile{swaminathanLEIALatentViewInvariant2025}

\bibitem[{Vora et~al.(2022)Vora, Radwan, Greff, Meyer, Genova, Sajjadi
  et~al.}]{voraNeSFNeuralSemantic2021}
Vora, S., Radwan, N., Greff, K., Meyer, H., Genova, K., Sajjadi, M. S.~M.,
  et~al. (2022).
\newblock {{NeSF}}: {{Neural Semantic Fields}} for {{Generalizable Semantic
  Segmentation}} of {{3D Scenes}}.
\newblock \emph{Trans. Mach. Learn. Res.} 2022
\bibAnnoteFile{voraNeSFNeuralSemantic2021}

\bibitem[{Wang et~al.(2025)Wang, Wu, Zhang, Yan, Liu, Luo
  et~al.}]{wangMultimodalChainofThoughtReasoning2025}
Wang, Y., Wu, S., Zhang, Y., Yan, S., Liu, Z., Luo, J., et~al. (2025).
\newblock Multimodal {{Chain-of-Thought Reasoning}}: {{A Comprehensive
  Survey}}.
\newblock \emph{arXiv preprint arXiv:2503.12605}
  \doi{10.48550/arXiv.2503.12605}
\bibAnnoteFile{wangMultimodalChainofThoughtReasoning2025}

\bibitem[{Wei et~al.(2022{\natexlab{a}})Wei, Chabra, Ma, Lassner, Zollhoefer,
  Rusinkiewicz et~al.}]{weiSelfsupervisedNeuralArticulated2022}
Wei, F., Chabra, R., Ma, L., Lassner, C., Zollhoefer, M., Rusinkiewicz, S.,
  et~al. (2022{\natexlab{a}}).
\newblock Self-supervised {{Neural Articulated Shape}} and {{Appearance
  Models}}.
\newblock In \emph{2022 {{IEEE}}/{{CVF Conference}} on {{Computer Vision}} and
  {{Pattern Recognition}} ({{CVPR}})} (New Orleans, LA, USA: IEEE),
  15795--15805.
\newblock \doi{10.1109/CVPR52688.2022.01536}
\bibAnnoteFile{weiSelfsupervisedNeuralArticulated2022}

\bibitem[{Wei et~al.(2022{\natexlab{b}})Wei, Wang, Schuurmans, Bosma, Ichter,
  Xia et~al.}]{weiChainofThoughtPromptingElicits2022}
Wei, J., Wang, X., Schuurmans, D., Bosma, M., Ichter, B., Xia, F., et~al.
  (2022{\natexlab{b}}).
\newblock Chain-of-{{Thought Prompting Elicits Reasoning}} in {{Large Language
  Models}}.
\newblock \emph{Advances in Neural Information Processing Systems} 35,
  24824--24837
\bibAnnoteFile{weiChainofThoughtPromptingElicits2022}

\bibitem[{Weng et~al.(2024)Weng, Wen, Tremblay, Blukis, Fox, Guibas
  et~al.}]{wengNeuralImplicitRepresentation2024}
Weng, Y., Wen, B., Tremblay, J., Blukis, V., Fox, D., Guibas, L., et~al.
  (2024).
\newblock Neural {{Implicit Representation}} for {{Building Digital Twins}} of
  {{Unknown Articulated Objects}}.
\newblock In \emph{2024 {{IEEE}}/{{CVF Conference}} on {{Computer Vision}} and
  {{Pattern Recognition}} ({{CVPR}})} (Seattle, WA, USA: IEEE), 3141--3150.
\newblock \doi{10.1109/CVPR52733.2024.00303}
\bibAnnoteFile{wengNeuralImplicitRepresentation2024}

\bibitem[{Wu et~al.(2025{\natexlab{a}})Wu, Liu, Hung, and
  Duan}]{wuSpatialMLLMBoostingMLLM2025}
Wu, D., Liu, F., Hung, Y.-H., and Duan, Y. (2025{\natexlab{a}}).
\newblock Spatial-{{MLLM}}: {{Boosting MLLM Capabilities}} in {{Visual-based
  Spatial Intelligence}}.
\newblock In \emph{Advances in Neural Information Processing Systems}. vol.~38
\bibAnnoteFile{wuSpatialMLLMBoostingMLLM2025}

\bibitem[{Wu et~al.(2025{\natexlab{b}})Wu, Liu, Linli, Huang, Song, Yu
  et~al.}]{wuREArtGSReconstructingGenerating2025}
Wu, D., Liu, L., Linli, Z., Huang, A., Song, L., Yu, Q., et~al.
  (2025{\natexlab{b}}).
\newblock {{REArtGS}}: {{Reconstructing}} and {{Generating Articulated
  Objects}} via {{3D Gaussian Splatting}} with {{Geometric}} and {{Motion
  Constraints}}.
\newblock In \emph{Advances in Neural Information Processing Systems}. vol.~38
\bibAnnoteFile{wuREArtGSReconstructingGenerating2025}

\bibitem[{Wu et~al.(2024)Wu, Yi, Fang, Xie, Zhang, Wei
  et~al.}]{wu4DGaussianSplatting2024}
Wu, G., Yi, T., Fang, J., Xie, L., Zhang, X., Wei, W., et~al. (2024).
\newblock {{4D Gaussian Splatting}} for {{Real-Time Dynamic Scene Rendering}}.
\newblock In \emph{Proceedings of the {{IEEE}}/{{CVF Conference}} on {{Computer
  Vision}} and {{Pattern Recognition}}}. 20310--20320
\bibAnnoteFile{wu4DGaussianSplatting2024}

\bibitem[{Xia et~al.(2025)Xia, Su, Memmel, Jain, Yu, {Mbiziwo-Tiapo}
  et~al.}]{xiaDRAWERDigitalReconstruction2025}
Xia, H., Su, E., Memmel, M., Jain, A., Yu, R., {Mbiziwo-Tiapo}, N., et~al.
  (2025).
\newblock {{DRAWER}}: {{Digital Reconstruction}} and {{Articulation With
  Environment Realism}}.
\newblock In \emph{Proceedings of the {{IEEE}}/{{CVF Conference}} on {{Computer
  Vision}} and {{Pattern Recognition}}}. 21771--21782
\bibAnnoteFile{xiaDRAWERDigitalReconstruction2025}

\bibitem[{Xiang et~al.(2020)Xiang, Qin, Mo, Xia, Zhu, Liu
  et~al.}]{xiangSAPIENSimulAtedPartBased2020a}
Xiang, F., Qin, Y., Mo, K., Xia, Y., Zhu, H., Liu, F., et~al. (2020).
\newblock {{SAPIEN}}: {{A SimulAted Part-Based Interactive ENvironment}}.
\newblock In \emph{Proceedings of the {{IEEE}}/{{CVF Conference}} on {{Computer
  Vision}} and {{Pattern Recognition}}}. 11097--11107
\bibAnnoteFile{xiangSAPIENSimulAtedPartBased2020a}

\bibitem[{Yin et~al.(2026)Yin, Ge, Wang, Li, Black, Darrell
  et~al.}]{yinVisionasInverseGraphicsAgentInterleaved2026}
Yin, S., Ge, J., Wang, Z.~Z., Li, X., Black, M.~J., Darrell, T., et~al. (2026).
\newblock Vision-as-{{Inverse-Graphics Agent}} via {{Interleaved Multimodal
  Reasoning}}.
\newblock \emph{arXiv preprint arXiv:2601.11109}
  \doi{10.48550/arXiv.2601.11109}
\bibAnnoteFile{yinVisionasInverseGraphicsAgentInterleaved2026}

\bibitem[{Yu et~al.(2021)Yu, Ye, Tancik, and
  Kanazawa}]{yuPixelNeRFNeuralRadiance2021}
Yu, A., Ye, V., Tancik, M., and Kanazawa, A. (2021).
\newblock {{pixelNeRF}}: {{Neural Radiance Fields}} from {{One}} or {{Few
  Images}}.
\newblock In \emph{2021 {{IEEE}}/{{CVF Conference}} on {{Computer Vision}} and
  {{Pattern Recognition}} ({{CVPR}})} (Nashville, TN, USA: IEEE), 4576--4585.
\newblock \doi{10.1109/CVPR46437.2021.00455}
\bibAnnoteFile{yuPixelNeRFNeuralRadiance2021}

\bibitem[{Yu et~al.(2025)Yu, Hao, Yuan, Zhang, Liu, Huo
  et~al.}]{yuGeneralizableArticulatedObject2025}
Yu, Q., Hao, C., Yuan, X., Zhang, L., Liu, L., Huo, Y., et~al. (2025).
\newblock Generalizable {{Articulated Object Perception}} with {{Superpoints}}.
\newblock In \emph{{{ICASSP}} 2025 - 2025 {{IEEE International Conference}} on
  {{Acoustics}}, {{Speech}} and {{Signal Processing}} ({{ICASSP}})}. 1--5.
\newblock \doi{10.1109/ICASSP49660.2025.10890874}
\bibAnnoteFile{yuGeneralizableArticulatedObject2025}

\bibitem[{Yu et~al.(2026)Yu, Shah, Wahed, Shen, Nguyen, and
  Lourentzou}]{yuPart2GSPartawareModeling2025}
Yu, T., Shah, V., Wahed, M., Shen, Y., Nguyen, K.~A., and Lourentzou, I.
  (2026).
\newblock Part$^2${{GS}}: {{Part-aware Modeling}} of {{Articulated Objects}}
  using {{3D Gaussian Splatting}}.
\newblock In \emph{Proceedings of the IEEE/CVF Conference on Computer Vision
  and Pattern Recognition (CVPR)}. 18913--18923
\bibAnnoteFile{yuPart2GSPartawareModeling2025}

\bibitem[{Zhang et~al.(2023)Zhang, Qiu, Pan, Yao, and
  Mei}]{zhangLearningNeuralImplicit2023}
Zhang, Y., Qiu, Z., Pan, Y., Yao, T., and Mei, T. (2023).
\newblock Learning {{Neural Implicit Surfaces}} with {{Object-Aware Radiance
  Fields}}.
\newblock In \emph{Proceedings of the {{IEEE}}/{{CVF International Conference}}
  on {{Computer Vision}}}. 17893--17902
\bibAnnoteFile{zhangLearningNeuralImplicit2023}

\bibitem[{Zhong et~al.(2024)Zhong, Pan, Stachniss, and
  Behley}]{zhong3DLiDARMapping2024}
Zhong, X., Pan, Y., Stachniss, C., and Behley, J. (2024).
\newblock {{3D LiDAR Mapping}} in {{Dynamic Environments}} using a {{4D
  Implicit Neural Representation}}.
\newblock In \emph{Proceedings of the {{IEEE}}/{{CVF Conference}} on {{Computer
  Vision}} and {{Pattern Recognition}}}. 15417--15427
\bibAnnoteFile{zhong3DLiDARMapping2024}

\bibitem[{Zitkovich et~al.(2023)Zitkovich, Yu, Xu, Xu, Xiao, Xia
  et~al.}]{zitkovichRT2VisionLanguageActionModels2023}
Zitkovich, B., Yu, T., Xu, S., Xu, P., Xiao, T., Xia, F., et~al. (2023).
\newblock {{RT-2}}: {{Vision-Language-Action Models Transfer Web Knowledge}} to
  {{Robotic Control}}.
\newblock In \emph{Proceedings of {{The}} 7th {{Conference}} on {{Robot
  Learning}}} (PMLR), 2165--2183
\bibAnnoteFile{zitkovichRT2VisionLanguageActionModels2023}

\end{thebibliography}
\end{document}